\documentclass[11pt,a4paper]{article}
\usepackage[utf8]{inputenc}
\usepackage[T1]{fontenc}
\usepackage{lmodern}
\usepackage[english]{babel}
\usepackage{microtype}
\usepackage[margin=1in]{geometry}
\usepackage{amsmath,amssymb,amsthm,mathtools}
\usepackage{graphicx}
\usepackage{booktabs}
\usepackage{multirow}
\usepackage{array}
\usepackage{float}
\usepackage{algorithm}
\usepackage{algpseudocode}
\usepackage{xcolor}
\usepackage[hidelinks]{hyperref}
\usepackage{enumitem}
\usepackage{tikz}
\usetikzlibrary{arrows.meta, positioning, calc, fit, backgrounds}
\usepackage{orcidlink}
\usepackage{pgfplots}
\pgfplotsset{compat=1.17}

\hypersetup{
  colorlinks=true,
  linkcolor=blue!50!black,
  citecolor=blue!50!black,
  urlcolor=blue!50!black
}

\newcommand{\R}{\mathbb{R}}

\newcommand{\E}{\mathbb{E}}
\newcommand{\PP}{\mathbb{P}}
\newcommand{\calS}{\mathcal{S}}
\newcommand{\calA}{\mathcal{A}}
\newcommand{\calG}{\mathcal{G}}
\newcommand{\calM}{\mathcal{M}}
\newcommand{\calT}{\mathcal{T}}
\newcommand{\calX}{\mathcal{X}}
\newcommand{\calN}{\mathcal{N}}
\newcommand{\norminf}[1]{\left\lVert #1 \right\rVert_\infty}
\newcommand{\LLM}{\mathrm{LLM}}
\newcommand{\Qs}{Q^\star}
\newcommand{\Vs}{V^\star}
\DeclareMathOperator*{\argmax}{arg\,max}
\DeclareMathOperator{\Done}{Done}

\theoremstyle{plain}
\newtheorem{theorem}{Theorem}[section]
\newtheorem{proposition}[theorem]{Proposition}
\newtheorem{lemma}[theorem]{Lemma}
\newtheorem{corollary}[theorem]{Corollary}
\theoremstyle{definition}
\newtheorem{definition}[theorem]{Definition}
\newtheorem{assumption}[theorem]{Assumption}
\theoremstyle{remark}
\newtheorem{remark}[theorem]{Remark}

\newcommand{\figorbox}[1]{%
  \IfFileExists{#1}{\includegraphics[width=\textwidth]{#1}}{%
    \fbox{\parbox[c][5cm][c]{0.9\textwidth}{\centering\small Figure file \texttt{\detokenize{#1}} not found.}}}}

\title{\vspace{-2em}\textbf{Convergence Dynamics of LLM-Augmented\\[2pt] Reinforcement Learning}}

\author{
  Christophe D.\ Hounwanou$^{1,2,*}$\,\orcidlink{0009-0006-2181-0952} \qquad
  John Emeka Eze$^{1}$\,\orcidlink{0009-0008-0688-5125} \qquad
  Ya\'e U.\ Gaba$^{2,3,4}$\,\orcidlink{0000-0001-8128-9704} \\[0.8em]
  {\small $^{1}$African Institute for Mathematical Sciences (AIMS), Rwanda} \\
  {\small $^{2}$AI Research and Innovation Nexus for Africa (AIRINA Labs), AI.Technipreneurs, B\'enin} \\
  {\small $^{3}$Sefako Makgatho Health Sciences University (SMU), South Africa} \\
  {\small $^{4}$African Center for Advanced Studies (ACAS), Cameroon} \\[0.8em]
  {\small $^{*}$Corresponding author: \href{mailto:christophe.hounwanou@aims.ac.rw}{\texttt{christophe.hounwanou@aims.ac.rw}}} \\[0.2em]
  {\small Code: \url{https://github.com/chrishounwanou/convergence-dynamics-llm-rl}}
}
\date{}

\begin{document}
\maketitle

\begin{abstract}
\noindent
Hybrid agents that pair a large language model (LLM) planner with a reinforcement learning (RL) controller can be formalized as a Goal-Augmented MDP (GA-MDP). In companion work we showed that when the LLM's per-state progress score is used as a bounded potential function, the induced reward shaping preserves the set of optimal policies, whatever the LLM's scoring errors. That fixed-point result says nothing about the \emph{dynamics} of training: how does LLM scoring error affect the convergence rate, the asymptotic value bias and the quality of the decisions taken along the way? We give three successively tighter answers. First, a generic perturbation argument shows that shaped Q-iteration with $L_\infty$ scoring error $B$ converges at rate $\gamma^N$ to within $(1+\gamma)B/(1-\gamma)$ of the oracle-shaped optimum. Second, a Q-space form of the Ng-Harada-Russell shaping identity on the augmented state space shows that the true asymptotic bias is exactly $\norminf{\varepsilon} \le B$, so the generic constant is pessimistic by a factor $(1+\gamma)/(1-\gamma)$; the same identity implies that the greedy policies and their suboptimality do not depend on the scoring error at all. Third, under a sub-Gaussian error model with parameter $\sigma$, the bias is at most $\sigma\sqrt{2\log(2|\calX|)}$ in expectation and with high probability, which improves on the worst case exactly when $\sigma < B/\sqrt{2\log(2|\calX|)}$. For policy-gradient methods we show that potential-based LLM shaping shifts the objective by a policy-independent constant and leaves advantages and temporal-difference residuals unchanged, so its only effect passes through the critic. Exact computations on a toy GA-MDP confirm every bound, and a structural DoorKey-6x6 model with a mock Gaussian LLM potential confirms the shaping identity to within 1\% and exhibits the predicted crossover between the worst-case and distributional regimes.
\end{abstract}


% =====================================================================
\section{Introduction}
\label{sec:intro}

Large language models are now routinely combined with reinforcement learning agents. The LLM contributes world knowledge and the ability to decompose a task stated in natural language into subgoals; the RL controller contributes grounded, reactive behaviour that the LLM cannot produce on its own. Systems in this family use the LLM to rank feasible skills~\cite{ahn2022saycan}, to act as a policy that is fine-tuned online~\cite{carta2023glam}, to suggest exploration goals~\cite{du2023ellm}, or to write or emit reward signals~\cite{kwon2023reward,xie2024text2reward,ma2024eureka,klissarov2024motif}.

When the LLM influences the reward, a basic question arises: can an inaccurate LLM steer the agent towards the wrong behaviour? In a companion paper~\cite{hounwanou2026policyinvariance} we formalized the hybrid LLM-planner and RL-controller architecture as a \emph{Goal-Augmented MDP} (GA-MDP) and gave a negative answer for one specific design. If the LLM's per-state progress score is used as a bounded potential function in the sense of Ng, Harada and Russell~\cite{ng1999shaping}, the induced shaping term does not change the set of optimal policies, however wrong the individual scores are. This is a \emph{fixed-point} guarantee. It describes where training ends, not how it gets there.

The present paper studies the dynamics. If the LLM's potential differs from an ideal reference potential by an error $\varepsilon$, how fast does shaped value iteration converge, how far are the learned values from the oracle values, and does the error delay the moment at which the greedy policy becomes optimal? We also ask what the answers mean for on-policy policy-gradient methods, which are the methods most often used to train the controller in practice.

\paragraph{Contributions.} All results are stated on the GA-MDP and hold for any bounded potential, so they apply to every LLM scorer used in this way.
\begin{enumerate}[leftmargin=1.5em, itemsep=2pt, topsep=2pt]
\item \textbf{Shaping identity on the augmented state space} (Section~\ref{sec:identity}). We lift the Q-space form of the Ng-Harada-Russell identity to the GA-MDP, both for optimal and for policy-specific value functions. Every later result is a consequence of it. As immediate corollaries, the optimal policies, the suboptimality gap of every policy and the advantage function are invariant under shaping.
\item \textbf{Convergence under bounded scoring error} (Section~\ref{sec:bounded}). A generic perturbation argument gives convergence at rate $\gamma^N$ with asymptotic bias at most $(1+\gamma)B/(1-\gamma)$ (Theorem~\ref{thm:t1a}). Using the identity, we prove that the true bias is exactly $\norminf{\varepsilon}$ and that the generic constant is pessimistic by the factor $(1+\gamma)/(1-\gamma)$, even though the one-step operator gap it relies on is tight (Theorem~\ref{thm:t1b}). We give a two-sided per-iterate bound (Corollary~\ref{cor:two-sided}) and show that the time at which greedy policies become optimal, and their performance loss, do not depend on $\varepsilon$ (Proposition~\ref{prop:decision}).
\item \textbf{Distributional scoring error} (Section~\ref{sec:distributional}). Under a sub-Gaussian error model, the asymptotic bias is at most $\sigma\sqrt{2\log(2|\calX|)}$ in expectation and with high probability (Theorem~\ref{thm:t1c}). We identify the exact threshold at which this bound improves on the worst case and bound the perturbation of individual temporal-difference targets.
\item \textbf{Policy-gradient implications} (Section~\ref{sec:pg}). Shaping shifts the expected return by a policy-independent constant; exact gradients, natural gradients, advantages and temporal-difference residuals are unchanged for every policy. With an approximate critic, shaping is equivalent to offsetting the critic by the potential, and the part attributable to LLM error has mean square at most $\sigma^2$.
\item \textbf{Measurement and verification} (Sections~\ref{sec:estimation} to~\ref{sec:illustrative}). We describe how to estimate the error parameters of a deployed LLM scorer, verify every bound by exact computation on a toy GA-MDP, and reproduce the regime crossover on a structural model of MiniGrid DoorKey-6x6~\cite{chevalier2023minigrid}.
\end{enumerate}

\paragraph{Organization.} Section~\ref{sec:related} reviews related work and Section~\ref{sec:prelim} fixes notation. Sections~\ref{sec:identity} to~\ref{sec:pg} contain the theory, Section~\ref{sec:estimation} the measurement protocol, and Sections~\ref{sec:numerical} and~\ref{sec:illustrative} the numerical evidence. Sections~\ref{sec:discussion} to~\ref{sec:conclusion} discuss the results, their limitations and future work. Appendix~\ref{app:maximal} proves the maximal inequality we use, Appendix~\ref{app:algo} gives the verification procedure and Appendix~\ref{app:notation} summarizes the notation.

% =====================================================================
\section{Related work}
\label{sec:related}

\paragraph{Potential-based reward shaping.} Ng, Harada and Russell~\cite{ng1999shaping} showed that adding $F(s,a,s') = \gamma\Phi(s') - \Phi(s)$ to the reward leaves the optimal policy unchanged and that, without further knowledge of the MDP, potential-based terms are the only shaping functions with this guarantee. Their proof rests on the identity $Q^\star_\Phi = Q^\star - \Phi$, which is the starting point of Section~\ref{sec:identity}. Wiewiora~\cite{wiewiora2003} showed that Q-learning with potential-based shaping behaves exactly like unshaped Q-learning initialized with $Q_0 + \Phi$, and Wiewiora, Cottrell and Elkan~\cite{wiewiora2003principled} extended shaping to potentials on state-action pairs (look-ahead and look-back advice). Harutyunyan et al.~\cite{harutyunyan2015expressing} showed how an arbitrary reward function can be turned into potential-based advice by learning a dynamic potential, and Devlin and Kudenko~\cite{devlin2012dynamic} proved that invariance survives when the potential changes over time, provided the change is accounted for in the shaping term. Grze\'s~\cite{grzes2017episodic} showed that in episodic tasks the guarantee requires the potential to vanish at terminal states. Gao and Toni~\cite{gao2015hierarchical} applied potential-based shaping to hierarchical RL, which is closest in spirit to the GA-MDP setting. All these works treat the potential as given. None asks how an \emph{erroneous} potential affects the convergence of value estimates, which is the question addressed here.

\paragraph{Error propagation in approximate dynamic programming.} The contraction property of Bellman operators in the sup norm and its consequences are classical~\cite{puterman1994mdp,bertsekas1996ndp}. Singh and Yee~\cite{singh1994upper} bounded the loss of the greedy policy of an approximate value function by a multiple of the approximation error divided by $1-\gamma$. Bertsekas and Tsitsiklis~\cite{bertsekas1996ndp} showed that approximate value iteration with per-step errors of size $\eta$ ends within $O(\eta/(1-\gamma))$ of the optimum, and Munos~\cite{munos2005error} and Munos and Szepesv\'ari~\cite{munos2008finite} refined such bounds to weighted norms and finite samples. Our Theorem~\ref{thm:t1a} is an instance of this generic reasoning. Our Theorem~\ref{thm:t1b} shows that, for errors that enter through a potential, the generic $1/(1-\gamma)$ amplification never materializes at the fixed point: the per-step errors telescope.

\paragraph{LLMs as sources of reward and guidance.} Kwon et al.~\cite{kwon2023reward} used an LLM as a proxy reward function that judges episodes against a textual objective. Text2Reward~\cite{xie2024text2reward} and Eureka~\cite{ma2024eureka} ask an LLM to write dense reward code, which is then refined with environment feedback. Motif~\cite{klissarov2024motif} distils LLM preferences over pairs of observations into an intrinsic reward, and ELLM~\cite{du2023ellm} rewards the agent for reaching goals proposed by an LLM. SayCan~\cite{ahn2022saycan} combines LLM skill scores with learned affordance values, and GLAM~\cite{carta2023glam} grounds an LLM policy through online RL in textual environments. These systems show that LLM feedback can accelerate learning, but the reward they produce is not of potential form in general, so they come without a guarantee that LLM errors leave the optimal policy unchanged. The companion paper~\cite{hounwanou2026policyinvariance} restricts the LLM to the role of a potential to obtain such a guarantee; the present paper quantifies its dynamic cost.

\paragraph{Goal-conditioned and hierarchical RL.} Conditioning the value function on a goal dates back to Kaelbling~\cite{kaelbling1993goals} and was scaled up by universal value function approximators~\cite{schaul2015uvfa}. The options framework~\cite{sutton1999options} formalizes temporally extended actions and the semi-MDPs they induce. The GA-MDP is a goal-conditioned MDP in which the goal is a natural-language subgoal produced by an LLM, and it can be read as a two-level hierarchy in which the LLM selects subgoals and the controller executes them.

\paragraph{Noisy rewards.} Wang, Liu and Li~\cite{wang2020perturbed} studied RL with rewards corrupted by a confusion matrix and proposed unbiased surrogate rewards. Their noise model perturbs the reward directly, so it can change the optimal policy unless corrected. In our setting the noise enters only through a potential, which is why the optimal policy is preserved without any correction and why the noise affects values but not decisions (Proposition~\ref{prop:decision}).

\paragraph{Policy-gradient theory.} The policy gradient theorem~\cite{sutton2000policy} expresses the gradient of the expected return through the advantage function. Generalized advantage estimation (GAE)~\cite{schulman2016gae} and proximal policy optimization (PPO)~\cite{schulman2017ppo} build practical estimators on top of it, and Agarwal et al.~\cite{agarwal2021theory} developed a convergence theory for exact and natural policy gradients. Section~\ref{sec:pg} uses these results to transfer our invariance statements to on-policy learning.

\paragraph{Concentration of maxima.} Bounds on the expected maximum of sub-Gaussian variables are standard~\cite{boucheron2013concentration,vershynin2018hdp}; we use them in Section~\ref{sec:distributional} and prove the version we need in Appendix~\ref{app:maximal}.

% =====================================================================
\section{Preliminaries}
\label{sec:prelim}

This section recalls the GA-MDP framework of the companion paper and fixes notation. Appendix~\ref{app:notation} collects the symbols.

\subsection{Discounted MDPs and Bellman operators}

A discounted MDP is a tuple $\calM = (\calS, \calA, P, R, \gamma, \rho_0)$ with finite state and action sets, transition kernel $P(s' \mid s, a)$, reward $R(s, a, s') \in [-R_{\max}, R_{\max}]$, discount factor $\gamma \in [0,1)$ and initial distribution $\rho_0$. For a policy $\pi$, $Q^\pi$ and $V^\pi$ denote its action-value and state-value functions, and $\Qs$, $\Vs$ the optimal ones. The Bellman optimality operator and the policy evaluation operator act on $Q \in \R^{\calS \times \calA}$ as
\begin{align*}
(\calT Q)(s,a) &= \E_{s' \sim P(\cdot \mid s,a)}\bigl[R(s,a,s') + \gamma \max_{a'} Q(s',a')\bigr],\\
(\calT^\pi Q)(s,a) &= \E_{s' \sim P(\cdot \mid s,a)}\Bigl[R(s,a,s') + \gamma \sum_{a'} \pi(a' \mid s') Q(s',a')\Bigr].
\end{align*}
Both are $\gamma$-contractions in $\norminf{\cdot}$; their unique fixed points are $\Qs$ and $Q^\pi$, and value iteration $Q_{N+1} = \calT Q_N$ converges to $\Qs$ at rate $\gamma^N$ from any starting point~\cite{puterman1994mdp,bertsekas1996ndp}. The contraction holds for any bounded reward, which we use repeatedly for shaped rewards.

\subsection{The Goal-Augmented MDP}

A task is described by a string $\ell$, and a state captioner $\phi : \calS \to \Sigma^\ast$ describes each state in text. A \emph{subgoal} $g \in \calG$ is a finite string emitted by the LLM planner, and $\calG$ is the set of subgoals the planner can produce. A completion oracle $\Done : \calS \times \calG \to \{0,1\}$ decides when a subgoal is achieved, at which point the planner emits the next one.

\begin{definition}[Goal-Augmented MDP]\label{def:gamdp}
Given $\calM$ and $\calG$, the GA-MDP is $\calM^\calG = (\calX, \calA, \tilde P, \tilde R_\Phi, \gamma, \tilde\rho_0)$ with augmented state space $\calX = \calS \times \calG$, augmented state $x = (s,g)$, transition kernel
\[
\tilde P\bigl((s',g') \mid (s,g), a\bigr) = P(s' \mid s,a)\, P^\calG(g' \mid s, g, s'),
\]
where $P^\calG$ is the subgoal kernel induced by the planner and the completion oracle, and reward
\[
\tilde R_\Phi(x, a, x') = R(s, a, s') + F_\Phi(x, x'), \qquad F_\Phi(x,x') = \gamma\Phi(x') - \Phi(x),
\]
for a bounded potential $\Phi : \calX \to \R$. The case $\Phi \equiv 0$ is the \emph{unshaped} GA-MDP.
\end{definition}

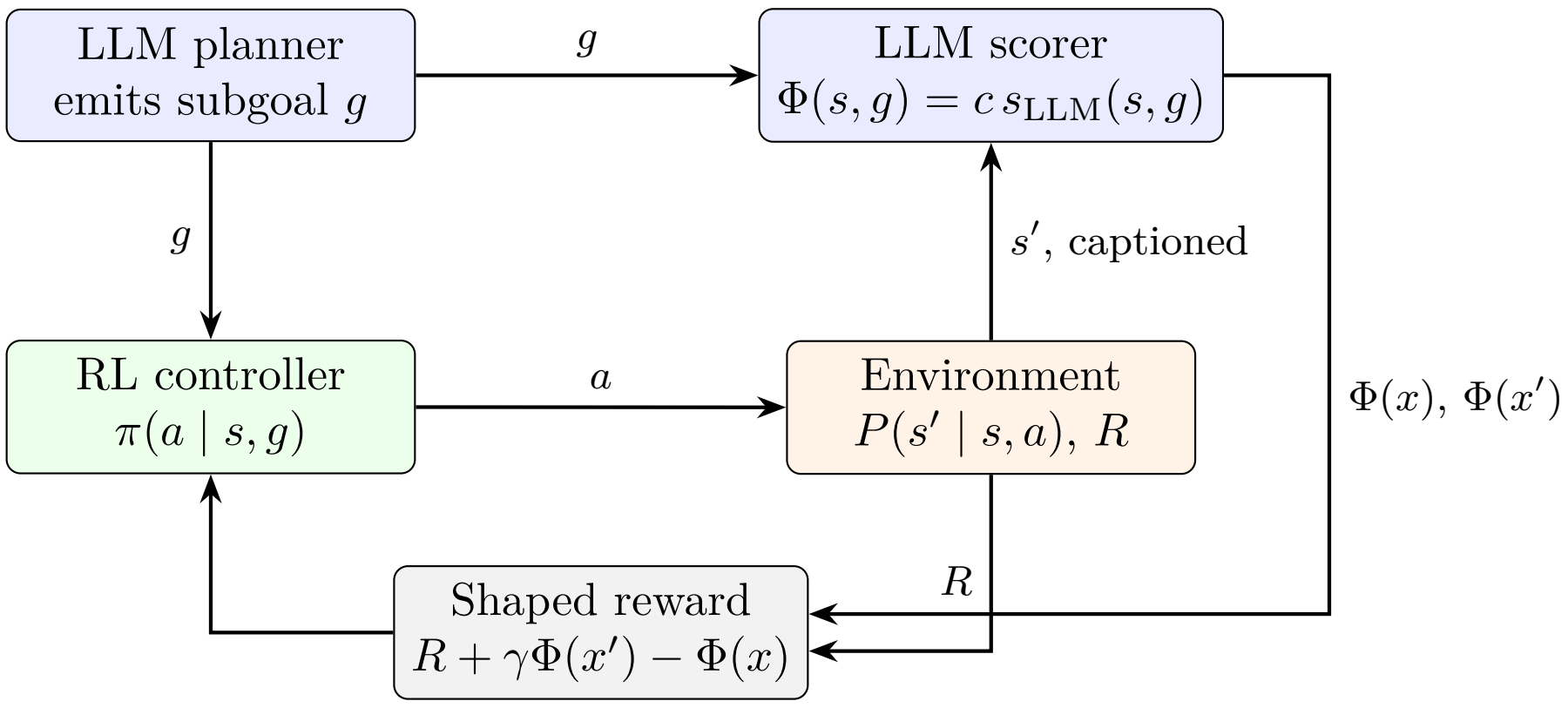
\begin{figure}[H]
\centering
\begin{tikzpicture}[
  box/.style={draw, rounded corners=3pt, minimum width=3.1cm, minimum height=1.0cm, align=center, font=\small},
  arr/.style={-{Stealth[length=2.2mm]}, thick},
  lbl/.style={font=\footnotesize, align=center}
]
\node[box, fill=blue!8] (planner) {LLM planner\\ emits subgoal $g$};
\node[box, fill=blue!8, right=2.6cm of planner] (scorer) {LLM scorer\\ $\Phi(s,g) = c\, s_{\LLM}(s,g)$};
\node[box, fill=green!8, below=1.5cm of planner] (ctrl) {RL controller\\ $\pi(a \mid s, g)$};
\node[box, fill=orange!10, below=1.5cm of scorer] (env) {Environment\\ $P(s' \mid s,a)$, $R$};
\node[box, fill=gray!10, below=1.2cm of $(ctrl)!0.5!(env)$] (shape) {Shaped reward\\ $R + \gamma\Phi(x') - \Phi(x)$};
\draw[arr] (planner) -- node[lbl, left] {$g$} (ctrl);
\draw[arr] (planner) -- node[lbl, above] {$g$} (scorer);
\draw[arr] (ctrl) -- node[lbl, above] {$a$} (env);
\draw[arr] (env.north) -- node[lbl, right] {$s'$, captioned} (scorer.south);
\draw[arr] (scorer.east) -- ++(0.8,0) |- node[lbl, pos=0.3, right] {$\Phi(x)$, $\Phi(x')$} ([yshift=4pt]shape.east);
\draw[arr] (env.south) |- node[lbl, pos=0.3, left] {$R$} ([yshift=-4pt]shape.east);
\draw[arr] (shape.west) -| (ctrl.south);
\end{tikzpicture}
\caption{The hybrid LLM-planner and RL-controller loop formalized by the GA-MDP. The planner emits subgoals (and re-plans when the completion oracle fires), the scorer turns the LLM's progress estimate into a potential, and the controller is trained on the task reward plus the potential-based shaping term.}
\label{fig:architecture}
\end{figure}

The task reward $R$ does not depend on the subgoal; the subgoal acts on learning only through the state seen by the controller and through the shaping term. Figure~\ref{fig:architecture} shows the resulting loop.

\subsection{LLM potential and shaping}

The LLM scorer returns a progress score $s_{\LLM}(s,g) \in [0,1]$ for the pair (state, subgoal), and the potential is $\Phi_{\LLM}(s,g) = c\, s_{\LLM}(s,g)$ with a scale $c > 0$. Throughout we assume the scores are computed once per augmented state and cached, so $\Phi_{\LLM}$ is a fixed function during training; Section~\ref{sec:limitations} discusses time-varying scores.

\begin{remark}[Which next potential enters the shaping term]\label{rem:form}
The shaping term must evaluate the potential at the \emph{next augmented state} $x' = (s', g')$, as in Definition~\ref{def:gamdp}. If one writes instead $\gamma\Phi(s', g) - \Phi(s, g)$, keeping the old subgoal, the two forms coincide on every transition where the subgoal does not change, but at a subgoal switch they differ by $\gamma\bigl(\Phi(s',g) - \Phi(s',g')\bigr)$. That residual does not telescope along trajectories and is not potential-based on $\calX$ in general, so the identities below would hold only up to an extra term. All results of this paper use the augmented-state form; Appendix~\ref{app:oldform} quantifies what changes with the other form.
\end{remark}

Bellman operators on the GA-MDP act on $Q \in \R^{\calX \times \calA}$. For a potential $\Phi$ and a policy $\pi$ on $\calX$ we write
\begin{align}
(\calT_\Phi Q)(x,a) &= \E_{x' \sim \tilde P(\cdot \mid x,a)}\bigl[R(s,a,s') + \gamma\Phi(x') - \Phi(x) + \gamma \max_{a'} Q(x',a')\bigr], \label{eq:bellman}\\
(\calT^\pi_\Phi Q)(x,a) &= \E_{x' \sim \tilde P(\cdot \mid x,a)}\Bigl[R(s,a,s') + \gamma\Phi(x') - \Phi(x) + \gamma \sum_{a'}\pi(a' \mid x') Q(x',a')\Bigr], \label{eq:bellman-pi}
\end{align}
with fixed points $\Qs_\Phi$ and $Q^\pi_\Phi$, and $\Vs_\Phi(x) = \max_a \Qs_\Phi(x,a)$, $V^\pi_\Phi(x) = \sum_a \pi(a \mid x) Q^\pi_\Phi(x,a)$. The index $0$ refers to the unshaped GA-MDP.

% =====================================================================
\section{The shaping identity on the GA-MDP}
\label{sec:identity}

All results of this paper follow from one algebraic fact: shaping with a potential shifts every value function by minus that potential, pointwise in the augmented state and independently of the action.

\begin{lemma}[Shaping identity, optimal values]\label{lem:shaping-identity}
For every bounded $\Phi : \calX \to \R$,
\begin{equation}
\Qs_\Phi(x,a) = \Qs_0(x,a) - \Phi(x) \quad\text{and}\quad \Vs_\Phi(x) = \Vs_0(x) - \Phi(x) \qquad \text{for all } (x,a).
\label{eq:shaping-identity}
\end{equation}
\end{lemma}

\begin{proof}
$\calT_\Phi$ is a $\gamma$-contraction in $\norminf{\cdot}$, so it has a unique fixed point by the Banach fixed-point theorem. Let $\tilde Q = \Qs_0 - \Phi$. Since $\Phi(x')$ does not depend on $a'$, $\max_{a'} \tilde Q(x',a') = \Vs_0(x') - \Phi(x')$, and
\begin{align*}
(\calT_\Phi \tilde Q)(x,a)
&= \E_{x'}\bigl[R(s,a,s') + \gamma\Phi(x') - \Phi(x) + \gamma\Vs_0(x') - \gamma\Phi(x')\bigr]\\
&= \E_{x'}\bigl[R(s,a,s') + \gamma\Vs_0(x')\bigr] - \Phi(x) = \Qs_0(x,a) - \Phi(x) = \tilde Q(x,a).
\end{align*}
Hence $\tilde Q$ is the fixed point, $\Qs_\Phi = \Qs_0 - \Phi$, and taking the maximum over $a$ gives the identity for $\Vs_\Phi$.
\end{proof}

\begin{lemma}[Shaping identity, fixed policy]\label{lem:shaping-identity-policy}
For every bounded $\Phi$ and every policy $\pi$ on $\calX$,
\begin{equation}
Q^\pi_\Phi(x,a) = Q^\pi_0(x,a) - \Phi(x) \quad\text{and}\quad V^\pi_\Phi(x) = V^\pi_0(x) - \Phi(x).
\label{eq:shaping-identity-policy}
\end{equation}
\end{lemma}

\begin{proof}
The argument is the same with $\calT^\pi_\Phi$ in place of $\calT_\Phi$. For $\tilde Q = Q^\pi_0 - \Phi$ we have $\sum_{a'}\pi(a' \mid x')\tilde Q(x',a') = V^\pi_0(x') - \Phi(x')$ because $\pi(\cdot \mid x')$ sums to one, so the $\gamma\Phi(x')$ terms cancel and $\calT^\pi_\Phi \tilde Q = Q^\pi_0 - \Phi = \tilde Q$. Averaging over $\pi(\cdot \mid x)$ gives the identity for $V^\pi_\Phi$.
\end{proof}

Lemma~\ref{lem:shaping-identity} is the Q-space form of the identity used by Ng, Harada and Russell~\cite{ng1999shaping}, lifted to $\calX = \calS \times \calG$; Lemma~\ref{lem:shaping-identity-policy} is its policy-evaluation analogue. Their content is that shaping changes \emph{levels} of value functions but never \emph{differences between actions}. Four consequences follow directly.

\begin{corollary}[Invariance of decisions]\label{cor:invariance}
For every bounded $\Phi$:
\begin{enumerate}[leftmargin=1.5em, itemsep=1pt, topsep=2pt, label=\textup{(\alph*)}]
\item $\argmax_a \Qs_\Phi(x,a) = \argmax_a \Qs_0(x,a)$ for every $x$, so the shaped and unshaped GA-MDPs have the same optimal policies;
\item for every policy $\pi$, $\Vs_\Phi - V^\pi_\Phi = \Vs_0 - V^\pi_0$, so every policy has the same suboptimality gap with and without shaping;
\item the advantage $A^\pi_\Phi(x,a) = Q^\pi_\Phi(x,a) - V^\pi_\Phi(x)$ equals $A^\pi_0(x,a)$ for every $\pi$;
\item the expected return $J_\Phi(\pi) = \E_{x_0 \sim \tilde\rho_0}[V^\pi_\Phi(x_0)]$ satisfies $J_\Phi(\pi) = J_0(\pi) - \E_{x_0 \sim \tilde\rho_0}[\Phi(x_0)]$, a shift that does not depend on $\pi$.
\end{enumerate}
\end{corollary}

\begin{proof}
(a) The shift $-\Phi(x)$ does not depend on $a$. (b) Subtract the two identities: $\Phi(x)$ cancels. (c) Subtract the two parts of Lemma~\ref{lem:shaping-identity-policy}. (d) Average the identity for $V^\pi_\Phi$ over $\tilde\rho_0$, which does not depend on $\pi$.
\end{proof}

Part (a) recovers the policy invariance of the companion paper on the augmented MDP; the companion paper further shows that optimal policies of $\calM^\calG$ project to optimal policies of $\calM$ under its subgoal-scheduling conditions~\cite{hounwanou2026policyinvariance}. Parts (b) to (d) are stronger: invariance holds for every policy, not only at the optimum.

\begin{corollary}[Distance between two shaped optima]\label{cor:two-potentials}
For any two bounded potentials $\Phi_1, \Phi_2$, $\Qs_{\Phi_1} - \Qs_{\Phi_2} = \Phi_2 - \Phi_1$ as functions of $(x,a)$, and in particular $\norminf{\Qs_{\Phi_1} - \Qs_{\Phi_2}} = \norminf{\Phi_1 - \Phi_2}$.
\end{corollary}

\begin{proof}
Apply Lemma~\ref{lem:shaping-identity} to each potential and subtract; $\Qs_0$ cancels.
\end{proof}

Corollary~\ref{cor:two-potentials} is the tool used in the next two sections: the distance between the optimum obtained with the LLM's potential and the optimum obtained with an ideal potential equals the sup-norm of the scoring error, with no dependence on $\gamma$, on the dynamics, or on the task reward.

% =====================================================================
\section{Convergence under bounded scoring error}
\label{sec:bounded}

\subsection{Setup}

Fix a bounded reference potential $\Phi^\star : \calX \to \R$, for example a well-calibrated progress estimate or the optimal value function itself, and let $\Phi_{\LLM}$ be the potential actually produced by the LLM. The scoring error and its sup norm are
\begin{equation}
\varepsilon(x) := \Phi_{\LLM}(x) - \Phi^\star(x), \qquad \norminf{\varepsilon} \le B.
\label{eq:error-def}
\end{equation}
Since $\Phi_{\LLM} = c\, s_{\LLM}$, the error scales linearly with $c$; all bounds below are therefore in units of the potential. We write $\calT_{\LLM} = \calT_{\Phi_{\LLM}}$ and $\calT^\star = \calT_{\Phi^\star}$, with fixed points $\Qs_{\LLM}$ and $\Qs_\star$. Shaped value iteration starts from any $Q_0$ and sets $Q_{N+1} = \calT_{\LLM} Q_N$. We measure progress against the oracle-shaped optimum $\Qs_\star$, which is what one would learn with a perfect scorer.

\paragraph{Choosing the reference potential.} The results hold for any bounded $\Phi^\star$, but two choices are natural. The first is $\Phi^\star = \Vs_0$, the optimal value of the unshaped GA-MDP. By Lemma~\ref{lem:shaping-identity}, $\Qs_\star(x,a) = \Qs_0(x,a) - \Vs_0(x)$ is then the optimal advantage: it is zero at optimal actions and negative elsewhere, so the oracle-shaped problem is, in a precise sense, the easiest one to learn. The second is a progress measure such as the probability of completing the current subgoal within a fixed horizon. For a task that pays reward $1$ on completion and $0$ otherwise, $\Vs_0(s,g)$ is the expected discounted completion indicator, which is close to the completion probability when $\gamma$ is close to $1$ and the horizon is short; the Monte-Carlo reference of Section~\ref{sec:estimation} is an estimate of this quantity under a fixed controller. In both cases $\varepsilon$ measures how far the LLM's score is from a quantity with a clear operational meaning, which is what makes $\sigma$ and $B$ interpretable.

\subsection{A generic perturbation bound}

The first result treats the scoring error as an arbitrary perturbation of the Bellman operator, which is how approximate dynamic programming usually handles errors~\cite{bertsekas1996ndp,munos2005error}.

\begin{theorem}[Generic convergence bound]\label{thm:t1a}
Under~\eqref{eq:error-def}, for every $Q_0$ and every $N \ge 0$,
\begin{equation}
\norminf{Q_N - \Qs_\star} \le \gamma^N \norminf{Q_0 - \Qs_\star} + \frac{(1+\gamma)B}{1-\gamma}.
\label{eq:t1a-bound}
\end{equation}
\end{theorem}

\begin{proof}
\emph{Operator gap.} The two operators differ only in the shaping term, so for any $Q$ and $(x,a)$,
\begin{equation}
\bigl|(\calT_{\LLM}Q)(x,a) - (\calT^\star Q)(x,a)\bigr| = \bigl|\gamma\E_{x'}[\varepsilon(x')] - \varepsilon(x)\bigr| \le (1+\gamma)B.
\label{eq:op-compare}
\end{equation}
\emph{Recursion.} Using $\calT^\star\Qs_\star = \Qs_\star$,
\[
Q_N - \Qs_\star = (\calT_{\LLM}Q_{N-1} - \calT^\star Q_{N-1}) + (\calT^\star Q_{N-1} - \calT^\star\Qs_\star).
\]
The first term is bounded by~\eqref{eq:op-compare} and the second by $\gamma\norminf{Q_{N-1} - \Qs_\star}$ by contraction. Hence $\norminf{Q_N - \Qs_\star} \le (1+\gamma)B + \gamma\norminf{Q_{N-1} - \Qs_\star}$, and unrolling gives
\[
\norminf{Q_N - \Qs_\star} \le \gamma^N\norminf{Q_0 - \Qs_\star} + (1+\gamma)B\sum_{k=0}^{N-1}\gamma^k \le \gamma^N\norminf{Q_0 - \Qs_\star} + \frac{(1+\gamma)B}{1-\gamma}. \qedhere
\]
\end{proof}

The first term of~\eqref{eq:t1a-bound} is the usual geometric contraction, at the same rate as unshaped value iteration. The second is a bias that grows like $1/(1-\gamma)$, exactly as in generic error-propagation bounds where an error of size $\eta$ per iteration accumulates to $\eta/(1-\gamma)$~\cite{bertsekas1996ndp,munos2008finite}. The bound is valid for any perturbation of size $(1+\gamma)B$, potential-based or not, which is also its weakness: it ignores the structure of the error.

\subsection{The sharp asymptotic bias}

\begin{theorem}[Sharp characterization]\label{thm:t1b}
Under~\eqref{eq:error-def}:
\begin{enumerate}[leftmargin=1.5em, itemsep=1pt, topsep=2pt, label=\textup{(\alph*)}]
\item \textbf{The operator gap is tight.} The bound~\eqref{eq:op-compare} cannot be improved: on any GA-MDP with two distinct augmented states $x_1 \ne x_2$ and an action $a_0$ that moves $x_1$ to $x_2$ deterministically, the choice $\varepsilon(x_1) = -B$, $\varepsilon(x_2) = B$ gives a gap of exactly $(1+\gamma)B$ at $(x_1,a_0)$ for every $Q$.
\item \textbf{The asymptotic bias equals the error.} $Q_N \to \Qs_{\LLM}$ geometrically, with $\norminf{Q_N - \Qs_{\LLM}} \le \gamma^N\norminf{Q_0 - \Qs_{\LLM}}$, and
\begin{equation}
\Qs_{\LLM}(x,a) - \Qs_\star(x,a) = -\varepsilon(x), \qquad \lim_{N\to\infty}\norminf{Q_N - \Qs_\star} = \norminf{\varepsilon} \le B.
\label{eq:t1b-sharp}
\end{equation}
\item \textbf{Looseness of Theorem~\ref{thm:t1a}.} When $\norminf{\varepsilon} = B$, the asymptotic constant of~\eqref{eq:t1a-bound} exceeds the true limit by the factor $(1+\gamma)/(1-\gamma)$, which equals $19$ for $\gamma = 0.9$ and $39$ for $\gamma = 0.95$.
\end{enumerate}
\end{theorem}

\begin{proof}
(a) At $(x_1, a_0)$ the expectation over $x'$ is the point mass at $x_2$, so the gap is $|\gamma\varepsilon(x_2) - \varepsilon(x_1)| = \gamma B + B$, for every $Q$.

(b) Geometric convergence to the fixed point is the contraction property of $\calT_{\LLM}$. The identity in~\eqref{eq:t1b-sharp} is Corollary~\ref{cor:two-potentials} with $\Phi_1 = \Phi_{\LLM}$ and $\Phi_2 = \Phi^\star$. The limit follows from $\bigl|\norminf{Q_N - \Qs_\star} - \norminf{\Qs_{\LLM} - \Qs_\star}\bigr| \le \norminf{Q_N - \Qs_{\LLM}} \to 0$.

(c) Divide $(1+\gamma)B/(1-\gamma)$ by $B$.
\end{proof}

Parts (a) and (c) together explain where the generic argument loses. Every single step can incur the full gap $(1+\gamma)B$, but the gaps do not add up. Along any trajectory the shaping errors form the telescoping sum $\sum_t \gamma^t(\gamma\varepsilon(x_{t+1}) - \varepsilon(x_t)) = -\varepsilon(x_0)$, so whatever is gained at one step is paid back at the next. The generic analysis bounds each term separately and misses this cancellation. Appendix~\ref{app:trajectory} states this telescoping identity at the level of returns.

\paragraph{A two-state example.} The following example makes the dynamics explicit. Let $\calX = \{x_1, x_2\}$ with a single action, deterministic transitions $x_1 \to x_2 \to x_2$, task reward $R \equiv 0$ and reference potential $\Phi^\star \equiv 0$, so that $\Qs_0 = \Qs_\star = 0$. Take the extremal errors of Theorem~\ref{thm:t1b}(a), $\varepsilon(x_1) = -B$ and $\varepsilon(x_2) = B$, and start from $Q_0 = 0$. A direct computation gives, for $N \ge 1$,
\[
Q_N(x_2) = -B(1-\gamma^N), \qquad Q_N(x_1) = B(1+\gamma^N).
\]
Indeed, $Q_{N}(x_2) = \gamma B - B + \gamma Q_{N-1}(x_2)$ and $Q_N(x_1) = \gamma B + B + \gamma Q_{N-1}(x_2)$. The error $\norminf{Q_N - \Qs_\star} = B(1+\gamma^N)$ reaches the full operator gap $(1+\gamma)B$ after one step and then \emph{decreases} to $B$; it never approaches the generic constant $(1+\gamma)B/(1-\gamma)$. Since $D_0 = \norminf{\Qs_{\LLM}} = B$, the upper bound of Corollary~\ref{cor:two-sided} below is attained with equality at every iteration.

\begin{figure}[H]
\centering
\includegraphics[width=0.62\textwidth]{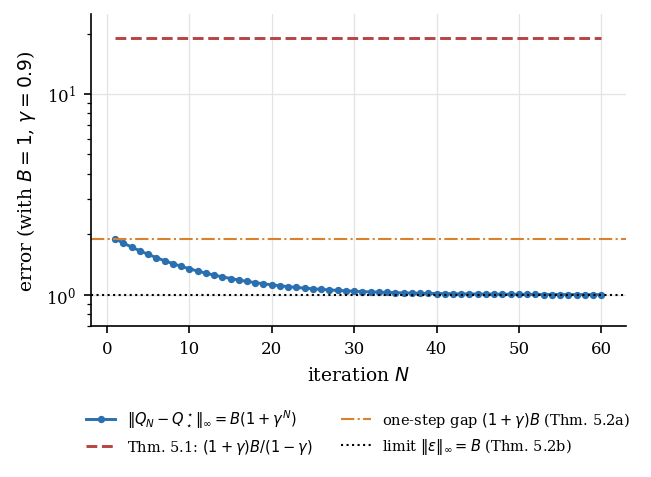}
\caption{The two-state example with $B = 1$ and $\gamma = 0.9$. The error reaches the one-step gap $(1+\gamma)B$ after the first iteration and then decreases to the limit $\norminf{\varepsilon} = B$; it never approaches the generic constant $(1+\gamma)B/(1-\gamma) = 19$.}
\label{fig:two-state}
\end{figure}

Figure~\ref{fig:two-state} shows the trajectory.

\begin{corollary}[Two-sided per-iterate bound]\label{cor:two-sided}
Let $D_0 = \norminf{Q_0 - \Qs_{\LLM}}$. For every $N \ge 0$,
\begin{equation}
\norminf{\varepsilon} - \gamma^N D_0 \;\le\; \norminf{Q_N - \Qs_\star} \;\le\; \norminf{\varepsilon} + \gamma^N D_0.
\label{eq:two-sided}
\end{equation}
Moreover $D_0 \le \norminf{Q_0 - \Qs_\star} + \norminf{\varepsilon}$.
\end{corollary}

\begin{proof}
Apply the triangle inequality to $Q_N - \Qs_\star = (Q_N - \Qs_{\LLM}) + (\Qs_{\LLM} - \Qs_\star)$, using Theorem~\ref{thm:t1b}(b) for both pieces. The bound on $D_0$ is the same triangle inequality at $N = 0$.
\end{proof}

Corollary~\ref{cor:two-sided} replaces~\eqref{eq:t1a-bound} at every iteration, not only in the limit. With $Q_0 = 0$ it gives $\norminf{Q_N - \Qs_\star} \le \norminf{\varepsilon}(1 + \gamma^N) + \gamma^N\norminf{\Qs_\star}$: the LLM error enters once, additively, instead of being amplified by $(1+\gamma)/(1-\gamma)$.

\subsection{Decision quality does not depend on the scoring error}

The bias of Theorem~\ref{thm:t1b} is a bias in values. The next result shows that it has no effect on the decisions taken by the greedy policy, at any iteration. Let $\calA^\star(x) = \argmax_a \Qs_0(x,a)$ and define the action gap
\[
\Delta = \min_{x \in \calX}\ \min_{a \notin \calA^\star(x)} \bigl(\Vs_0(x) - \Qs_0(x,a)\bigr),
\]
with the convention $\Delta = +\infty$ if every action is optimal everywhere. By Lemma~\ref{lem:shaping-identity}, $\Delta$ is the same for every potential.

\begin{proposition}[Greedy policies along shaped value iteration]\label{prop:decision}
Let $\pi_N$ be any greedy policy with respect to $Q_N$ and $D_0 = \norminf{Q_0 - \Qs_{\LLM}}$.
\begin{enumerate}[leftmargin=1.5em, itemsep=1pt, topsep=2pt, label=\textup{(\alph*)}]
\item If $\gamma^N D_0 < \Delta/2$, then $\pi_N(x) \in \calA^\star(x)$ for every $x$, that is, $\pi_N$ is optimal for the unshaped GA-MDP.
\item For every $N$, $\norminf{\Vs_0 - V^{\pi_N}_0} \le 2\gamma^N D_0/(1-\gamma)$, and the same bound holds for the shaped suboptimality $\Vs_{\LLM} - V^{\pi_N}_{\LLM}$.
\end{enumerate}
Neither statement involves $\varepsilon$ except through $D_0$, which depends only on the initialization. In particular, part (a) holds for all $N > \log(2D_0/\Delta)/\log(1/\gamma)$.
\end{proposition}

\begin{proof}
Let $\hat Q = Q_N + \Phi_{\LLM}$. Since $\Phi_{\LLM}(x)$ does not depend on $a$, $\pi_N$ is also greedy with respect to $\hat Q$, and by Lemma~\ref{lem:shaping-identity}, $\hat Q - \Qs_0 = Q_N - \Qs_{\LLM}$, so $\norminf{\hat Q - \Qs_0} \le \gamma^N D_0$ by Theorem~\ref{thm:t1b}(b).

(a) If $a \notin \calA^\star(x)$ and $a^\star \in \calA^\star(x)$, then $\hat Q(x,a^\star) - \hat Q(x,a) \ge \Qs_0(x,a^\star) - \Qs_0(x,a) - 2\gamma^N D_0 \ge \Delta - 2\gamma^N D_0 > 0$, so $a$ is not greedy.

(b) The greedy policy of a Q-function within $\eta$ of $\Qs_0$ in sup norm loses at most $2\eta/(1-\gamma)$ in value~\cite{singh1994upper,bertsekas1996ndp} (Lemma~\ref{lem:greedy-loss} in Appendix~\ref{app:greedy}); apply this with $\eta = \gamma^N D_0$. The shaped suboptimality is equal by Corollary~\ref{cor:invariance}(b).
\end{proof}

\begin{remark}[Reading the results together]\label{rem:reading}
The LLM's scoring error has three distinct effects. It does not change the set of optimal policies (Corollary~\ref{cor:invariance}); it does not delay the time at which greedy decisions become optimal or increase their loss (Proposition~\ref{prop:decision}); and it shifts the learned values by exactly $-\varepsilon$ (Theorem~\ref{thm:t1b}). The value shift matters whenever the learned values are used for something other than choosing actions, for example as a critic baseline, for thresholding risk, or for comparing tasks. Sections~\ref{sec:distributional} and~\ref{sec:pg} quantify it.
\end{remark}

\begin{remark}[Scope of the tabular analysis]
The results above concern exact value iteration with a fixed potential. With sampled updates, such as Q-learning, the shaping term also changes the variance of the targets and, through Wiewiora's equivalence~\cite{wiewiora2003}, acts as an initialization offset $\Phi_{\LLM}$; the fixed point is unchanged but the transient can differ. Section~\ref{sec:distributional} bounds the perturbation of individual targets, and Section~\ref{sec:pg} treats the on-policy case.
\end{remark}

% =====================================================================
\section{Distributional scoring error}
\label{sec:distributional}

The bound $\norminf{\varepsilon} \le B$ treats the LLM as an adversary that may place its worst error anywhere. A miscalibrated but honest scorer behaves differently: most errors are small and a few are large. This section models the error as random and bounds the bias in terms of its scale.

\begin{assumption}[Sub-Gaussian scoring error]\label{ass:subgaussian}
The errors $\{\varepsilon(x)\}_{x\in\calX}$ are zero-mean and $\sigma^2$-sub-Gaussian:
\[
\E[\varepsilon(x)] = 0 \quad\text{and}\quad \E\bigl[e^{\lambda\varepsilon(x)}\bigr] \le e^{\lambda^2\sigma^2/2} \quad \text{for all } \lambda \in \R,\ x \in \calX.
\]
Independence across augmented states is \emph{not} required for Theorem~\ref{thm:t1c}; it is used only in Proposition~\ref{prop:td}.
\end{assumption}

The randomness is over the LLM's scoring, for example over prompts, sampling or the choice of model; once the scores are cached, $\varepsilon$ is a fixed function. Bounded errors in $[-B,B]$ satisfy the assumption with $\sigma = B$ by Hoeffding's lemma, uniform errors on $[-B,B]$ with $\sigma = B/\sqrt3$, and Gaussian errors $\calN(0,\sigma^2)$ with parameter exactly $\sigma$~\cite{boucheron2013concentration,vershynin2018hdp}. The zero-mean condition is a matter of calibration: a constant offset in the LLM's scores can be absorbed into $\Phi^\star$, and Corollary~\ref{cor:two-potentials} shows it only shifts values uniformly.

\begin{theorem}[Distributional bias]\label{thm:t1c}
Under Assumption~\ref{ass:subgaussian}:
\begin{enumerate}[leftmargin=1.5em, itemsep=1pt, topsep=2pt, label=\textup{(\alph*)}]
\item $\E\bigl[\norminf{\Qs_{\LLM} - \Qs_\star}\bigr] \le \sigma\sqrt{2\log(2|\calX|)}$;
\item for every $\delta \in (0,1)$, with probability at least $1-\delta$, $\norminf{\Qs_{\LLM} - \Qs_\star} \le \sigma\sqrt{2\log(2|\calX|/\delta)}$;
\item for every $N$, $\E\bigl[\norminf{Q_N - \Qs_\star}\bigr] \le \sigma\sqrt{2\log(2|\calX|)} + \gamma^N\,\E[D_0]$, with $D_0$ as in Corollary~\ref{cor:two-sided}.
\end{enumerate}
\end{theorem}

\begin{proof}
By Theorem~\ref{thm:t1b}(b), $\norminf{\Qs_{\LLM} - \Qs_\star} = \max_{x}|\varepsilon(x)|$, the maximum of $|\calX|$ absolute values of $\sigma^2$-sub-Gaussian variables. Part (a) is the maximal inequality of Lemma~\ref{lem:maximal} (Appendix~\ref{app:maximal}) with $n = |\calX|$. For (b), the sub-Gaussian tail bound $\PP(|\varepsilon(x)| \ge t) \le 2e^{-t^2/(2\sigma^2)}$ and a union bound give $\PP(\max_x|\varepsilon(x)| \ge t) \le 2|\calX|e^{-t^2/(2\sigma^2)}$; setting the right-hand side to $\delta$ gives the threshold. Part (c) takes expectations in the upper bound of~\eqref{eq:two-sided} and applies (a).
\end{proof}

The logarithmic dependence on $|\calX|$ cannot be removed in general: for independent Gaussian errors the expected maximum is of order $\sigma\sqrt{\log|\calX|}$ from below as well~\cite{vershynin2018hdp}. Comparing Theorem~\ref{thm:t1c}(a) with the worst case $B$ gives an explicit crossover.

\begin{proposition}[Which bound is tighter]\label{prop:crossover}
Suppose the errors satisfy both $\norminf{\varepsilon} \le B$ and Assumption~\ref{ass:subgaussian}. Then $\E\norminf{\Qs_{\LLM} - \Qs_\star} \le \min\{B,\ \sigma\sqrt{2\log(2|\calX|)}\}$, and the distributional bound is the smaller one if and only if
\[
\sigma < \sigma^\dagger := \frac{B}{\sqrt{2\log(2|\calX|)}}.
\]
\end{proposition}

\begin{proof}
Both bounds hold, so their minimum does; the threshold is the value of $\sigma$ at which they are equal.
\end{proof}

\begin{figure}[t]
\centering
\begin{tikzpicture}
\begin{axis}[
  width=0.72\textwidth, height=5.4cm,
  xlabel={noise scale $\sigma$}, ylabel={bound on the asymptotic bias},
  xmin=0, xmax=0.3, ymin=0, ymax=1.1,
  legend style={font=\footnotesize, draw=none},
  tick label style={font=\footnotesize, /pgf/number format/fixed}, label style={font=\small},
  xtick={0,0.05,0.1,0.15,0.2,0.25,0.3}, scaled x ticks=false,
  legend style={at={(0.03,0.97)}, anchor=north west, fill=white, fill opacity=0.9, text opacity=1},
  grid=major, grid style={gray!20}
]
\addplot[domain=0:0.3, samples=2, thick, red!70!black] {0.5};
\addlegendentry{worst case $B = 0.5$}
\addplot[domain=0:0.3, samples=2, thick, blue!70!black, dashed] {x*sqrt(2*ln(1152))};
\addlegendentry{distributional $\sigma\sqrt{2\log(2|\calX|)}$}
\addplot[only marks, mark=*, mark size=1.6pt, black] coordinates {(0.133,0.5)};
\draw[gray, dotted, thick] (axis cs:0.133,0) -- (axis cs:0.133,0.5);
\node[font=\footnotesize, anchor=north west] at (axis cs:0.137,0.47) {$\sigma^\dagger \approx 0.133$};
\end{axis}
\end{tikzpicture}
\caption{The two a priori bounds of Proposition~\ref{prop:crossover} for $|\calX| = 576$ and $B = 0.5$, the setting of Section~\ref{sec:illustrative}. The distributional bound is the better one to the left of $\sigma^\dagger$.}
\label{fig:crossover}
\end{figure}
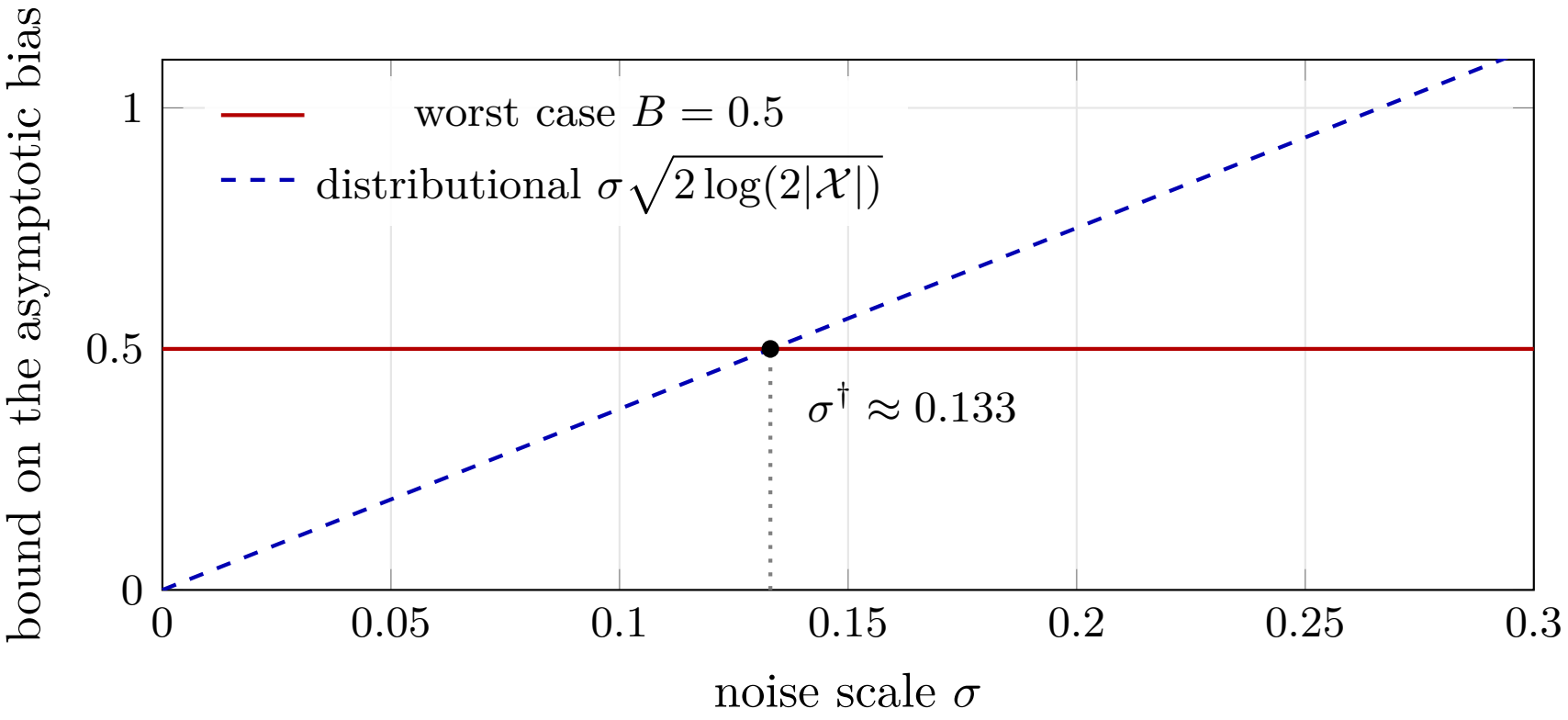

For $|\calX| = 576$ and $B = 0.5$, $\sigma^\dagger \approx 0.133$; for $|\calX| = 2400$ and $B = 0.6$, $\sigma^\dagger \approx 0.146$. The improvement is therefore real for well-calibrated scorers but modest in size: because of the $\sqrt{\log|\calX|}$ factor, the distributional bound wins only when the typical error is several times smaller than the largest one. Section~\ref{sec:illustrative} observes this crossover numerically, and Figure~\ref{fig:crossover} plots the two bounds.

The asymptotic bias is a global quantity. A learner that updates from individual transitions sees instead the error in each shaped target, which is controlled as follows.

\begin{proposition}[Perturbation of one-step targets]\label{prop:td}
For a transition $x \to x'$, the difference between the LLM-shaped and the oracle-shaped one-step target is
\[
\xi(x,x') := \bigl(\gamma\Phi_{\LLM}(x') - \Phi_{\LLM}(x)\bigr) - \bigl(\gamma\Phi^\star(x') - \Phi^\star(x)\bigr) = \gamma\varepsilon(x') - \varepsilon(x).
\]
Always $|\xi(x,x')| \le (1+\gamma)\norminf{\varepsilon}$. If in addition the errors at distinct augmented states are independent, then $\xi(x,x')$ is zero-mean and sub-Gaussian with variance proxy $(1+\gamma^2)\sigma^2$ when $x' \ne x$, and $(1-\gamma)^2\sigma^2$ when $x' = x$.
\end{proposition}

\begin{proof}
The first bound is the triangle inequality. For $x' \ne x$, independence gives $\E e^{\lambda\xi} = \E e^{\lambda\gamma\varepsilon(x')}\,\E e^{-\lambda\varepsilon(x)} \le e^{\lambda^2(\gamma^2+1)\sigma^2/2}$. For $x' = x$, $\xi = (\gamma-1)\varepsilon(x)$.
\end{proof}

Proposition~\ref{prop:td} shows that a sampled update sees a target perturbation of typical size $\sigma\sqrt{1+\gamma^2} \le \sigma\sqrt2$, not $B$ and not $B/(1-\gamma)$. Since $\varepsilon$ is frozen once the scores are cached, $\xi$ is a fixed function of the transition rather than fresh noise at each visit; this is why its accumulated effect telescopes to $-\varepsilon$ at the fixed point instead of averaging out.

\begin{remark}[Heavier tails]
If the scores have heavier tails, for example sub-exponential errors with scale $K$, the same union-bound argument gives an expected maximum of order $K\log|\calX|$ instead of $\sigma\sqrt{\log|\calX|}$~\cite{vershynin2018hdp,boucheron2013concentration}. Theorem~\ref{thm:t1b}, which is deterministic, is unaffected.
\end{remark}

% =====================================================================
\section{Implications for policy-gradient methods}
\label{sec:pg}

The controller of a hybrid agent is usually trained with an on-policy actor-critic method such as PPO~\cite{schulman2017ppo}, not with value iteration. This section transfers the results to that setting.

\paragraph{Exact gradients.} By the policy gradient theorem~\cite{sutton2000policy}, for a differentiable policy $\pi_\theta$,
\[
\nabla_\theta J_\Phi(\pi_\theta) = \frac{1}{1-\gamma}\,\E_{x \sim d^{\pi_\theta},\, a \sim \pi_\theta(\cdot \mid x)}\bigl[\nabla_\theta\log\pi_\theta(a \mid x)\, A^{\pi_\theta}_\Phi(x,a)\bigr],
\]
where $d^{\pi_\theta}$ is the discounted state-visitation distribution of the GA-MDP, which does not depend on $\Phi$. By Corollary~\ref{cor:invariance}(c) the integrand is the same for every potential, and by Corollary~\ref{cor:invariance}(d) so is the objective up to a constant. Consequently the exact policy gradient, the natural policy gradient (whose Fisher matrix depends only on $\pi_\theta$) and every stationary point are identical with and without shaping, and with any LLM potential. Convergence guarantees for exact and natural policy gradients~\cite{agarwal2021theory} therefore hold verbatim, with the same constants, for the shaped GA-MDP.

\paragraph{Temporal-difference residuals and GAE.} Practical methods estimate advantages from temporal-difference residuals. For a critic $V$ and a transition $(x, a, r, x')$, the shaped residual is $\delta^\Phi = r + \gamma\Phi(x') - \Phi(x) + \gamma V(x') - V(x)$.

\begin{proposition}[Residual invariance]\label{prop:gae}
Let $\delta^0_t$ be the unshaped residual computed with the critic $V^\pi_0$ and $\delta^\Phi_t$ the shaped residual computed with the critic $V^\pi_\Phi$. Then $\delta^\Phi_t = \delta^0_t$ for every transition. Consequently, GAE$(\lambda)$~\cite{schulman2016gae} returns the same advantage estimates with and without shaping, for every $\lambda \in [0,1]$.

More generally, for an arbitrary critic $\hat V$, the shaped residual with critic $\hat V$ equals the unshaped residual with critic $\hat V + \Phi$.
\end{proposition}

\begin{proof}
Substitute $V^\pi_\Phi = V^\pi_0 - \Phi$ (Lemma~\ref{lem:shaping-identity-policy}): $r + \gamma\Phi(x') - \Phi(x) + \gamma V^\pi_0(x') - \gamma\Phi(x') - V^\pi_0(x) + \Phi(x) = \delta^0_t$. The general statement is the same computation with $\hat V$ in place of $V^\pi_\Phi$. GAE is a fixed linear combination of residuals, so it inherits the identity.
\end{proof}

The second part of Proposition~\ref{prop:gae} is the actor-critic analogue of Wiewiora's equivalence between shaping and Q-value initialization~\cite{wiewiora2003}: shaping is the same as offsetting the critic by $\Phi$. All effects of the LLM potential on PPO-style training therefore pass through the critic's ability to represent $V^\pi_0 - \Phi_{\LLM}$.

\begin{proposition}[What the critic must absorb]\label{prop:critic}
For every policy $\pi$, the LLM-shaped critic target and the oracle-shaped critic target differ by exactly $V^\pi_{\LLM} - V^\pi_\star = -\varepsilon$. Under Assumption~\ref{ass:subgaussian}, for any distribution $d$ over $\calX$ that does not depend on $\varepsilon$,
\[
\E_\varepsilon\Bigl[\E_{x\sim d}\bigl[\varepsilon(x)^2\bigr]\Bigr] \le \sigma^2 \quad\text{and}\quad \E_\varepsilon\Bigl[\sup_{x}|V^\pi_{\LLM}(x) - V^\pi_\star(x)|\Bigr] \le \sigma\sqrt{2\log(2|\calX|)}.
\]
\end{proposition}

\begin{proof}
The first statement is Lemma~\ref{lem:shaping-identity-policy} applied to both potentials. A $\sigma^2$-sub-Gaussian variable has variance at most $\sigma^2$, which gives the mean-square bound after exchanging expectations. The sup bound is Lemma~\ref{lem:maximal}.
\end{proof}

A tabular critic represents $-\varepsilon$ exactly and incurs no cost. A critic with limited capacity sees $-\varepsilon$ as an additional target component; if the errors are unstructured, this component cannot be generalized and acts as irreducible fitting noise of mean square at most $\sigma^2$, which enters advantage estimates through the second part of Proposition~\ref{prop:gae}. This is the precise sense in which the LLM error only affects the critic.

% =====================================================================
\section{Estimating the error parameters in practice}
\label{sec:estimation}

Theorems~\ref{thm:t1b} and~\ref{thm:t1c} are useful only if $\sigma$ and $B$ can be measured for a deployed scorer. This section explains why existing measurements do not provide them, describes a procedure that does, and works through a numerical example.

\paragraph{Why the planner audit is not enough.} The planner audit of the companion paper (Qwen-2.5:14b~\cite{qwen2024qwen25} on 20 MiniGrid tasks~\cite{chevalier2023minigrid}) measures \emph{plan quality}: parse rate, plan length, ground-truth coverage of subgoals and extraneous subgoals~\cite{hounwanou2026policyinvariance}. It uses the planning prompt but not the scoring prompt, and the DoorKey-6x6 pilot ran with $c = 0$, that is, with shaping disabled. No potential values were recorded, so $\sigma$ and $B$ cannot be read from those experiments.

\paragraph{Estimation procedure.} For each environment $e$:
\begin{enumerate}[leftmargin=1.5em, itemsep=1pt, topsep=2pt]
\item Sample $n = 200$ pairs $(s, g)$ from rollouts of a frozen controller, with subgoals produced by the planning prompt and states described by the captioner of the companion paper.
\item Query the scoring prompt on each pair and record $\Phi_{\LLM}(s,g) = c\,s_{\LLM}(s,g)$.
\item Estimate a reference $\Phi^\star(s,g)$ by Monte-Carlo rollouts of the frozen controller from $s$, using $c$ times the empirical probability of completing $g$ within 50 steps.
\item Report $\hat\sigma_e$, the empirical standard deviation of $\Phi_{\LLM} - \Phi^\star$, and $\hat B_e$, the largest observed absolute error. A constant offset in the errors should be reported separately and removed before computing $\hat\sigma_e$, as discussed after Assumption~\ref{ass:subgaussian}.
\end{enumerate}
The cost is about 200 LLM calls and a few MiniGrid rollouts per environment, well under one hour of wall time.

Two cautions apply. First, $\hat B_e$ is a maximum over $n$ sampled states, not over all of $\calX$, so it underestimates $\norminf{\varepsilon}$; Theorem~\ref{thm:t1c}(b) with $\hat\sigma_e$ is the principled way to extrapolate to the full augmented space. Second, the Monte-Carlo reference itself has sampling error, which inflates $\hat\sigma_e$; using enough rollouts per pair to make this error small relative to $\hat\sigma_e$ is part of the protocol.

\paragraph{Worked example.} Take, for illustration only, $\hat\sigma = 0.10$, $\hat B = 0.60$ and $\gamma = 0.9$, on a DoorKey-6x6 GA-MDP with $|\calS| \approx 300$ and $|\calG| \approx 8$, so $|\calX| \approx 2400$. Table~\ref{tab:worked} evaluates the three bounds.

\begin{table}[h]
\centering
\small
\begin{tabular}{@{}lcl@{}}
\toprule
Bound & Value & Status \\
\midrule
Theorem~\ref{thm:t1a}: $(1+\gamma)\hat B/(1-\gamma)$ & $11.4$ & valid, pessimistic by $19\times$ \\
Theorem~\ref{thm:t1b}: $\hat B$ & $0.60$ & exact if $\norminf{\varepsilon} = \hat B$ \\
Theorem~\ref{thm:t1c}(a): $\hat\sigma\sqrt{2\log(2|\calX|)}$ & $0.41$ & expected value \\
Theorem~\ref{thm:t1c}(b), $\delta = 0.05$: $\hat\sigma\sqrt{2\log(2|\calX|/\delta)}$ & $0.48$ & with probability $0.95$ \\
\bottomrule
\end{tabular}
\caption{Bounds on the asymptotic Q-value bias for the illustrative parameters. Here $\hat\sigma = 0.10 < \sigma^\dagger \approx 0.146$, so the distributional bound is the tighter one, by a factor of about $1.5$.}
\label{tab:worked}
\end{table}

The predicted bias is about $0.4$ in sup norm, against a value range of about $1$, and by Proposition~\ref{prop:decision} it has no effect on greedy decisions. The transient term is negligible after a few dozen iterations: with $D_0 \approx 1$ and $\gamma = 0.9$, $\gamma^N D_0 < 10^{-3}$ once $N \ge 66$. These numbers are placeholders; the empirical sequel will replace them with measured values, and the procedure above, not the specific numbers, is the commitment of this paper.

% =====================================================================
\section{Numerical verification on a toy GA-MDP}
\label{sec:numerical}

On a small GA-MDP every quantity in Sections~\ref{sec:identity} and~\ref{sec:bounded} can be computed to machine precision, so the bounds can be checked directly. The aim is not to make claims about real environments but to confirm that each statement describes the iterates correctly. Appendix~\ref{app:algo} gives the procedure.

\paragraph{Design.} We generate a random deterministic GA-MDP with $|\calS| = 5$, $|\calA| = 3$ and $|\calG| = 2$, so $|\calX| = 10$, and $\gamma = 0.9$. A reference potential $\Phi^\star$ is drawn at random. Shaped value iteration runs from $Q_0 = 0$ for $N = 80$ iterations under two error regimes. In the \emph{adversarial} regime two coordinates of $\varepsilon$ are pinned to $\pm B$ so that $\norminf{\varepsilon} = B$ exactly. In the \emph{distributional} regime $\varepsilon$ is drawn i.i.d.\ uniform on $[-B,B]$. We use $B \in \{0.1, 0.5, 1.0, 2.0\}$ and 10 independent draws per cell. At each iteration we record $\norminf{Q_N - \Qs_\star}$, where $\Qs_\star = \Qs_0 - \Phi^\star$ by Lemma~\ref{lem:shaping-identity}; the script also asserts that the fixed point of $\calT_{\LLM}$ coincides with $\Qs_0 - \Phi_{\LLM}$ to a tolerance of $10^{-9}$.

\begin{figure}[H]
\centering
\figorbox{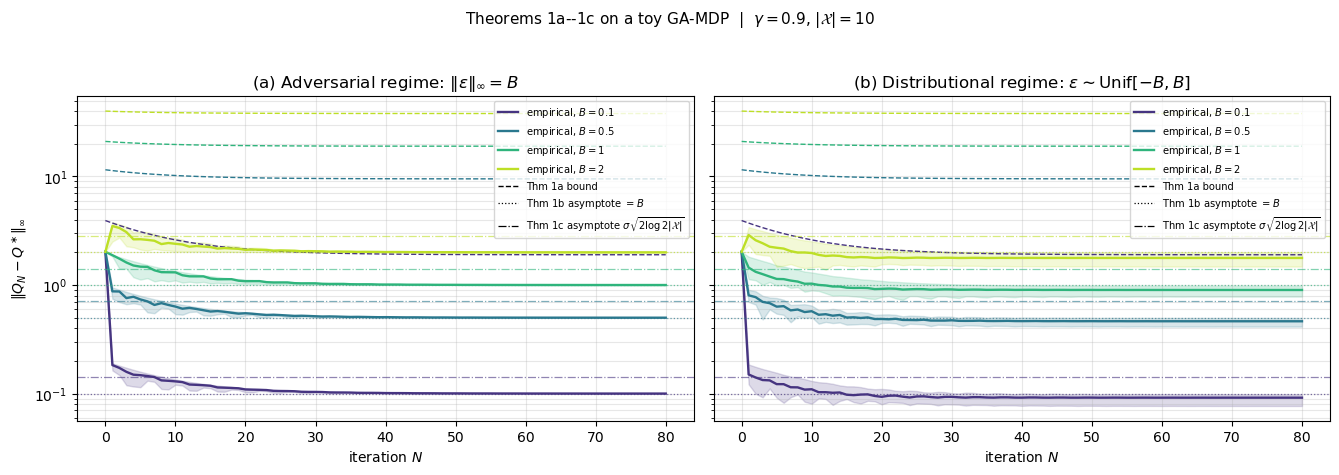}
\caption{Numerical verification on a toy GA-MDP ($|\calS|=5$, $|\calA|=3$, $|\calG|=2$, $|\calX|=10$, $\gamma=0.9$). Solid lines: empirical $\norminf{Q_N - \Qs_\star}$ under four values of $B$; shaded bands: minimum and maximum over 10 draws. Dashed lines: the bound of Theorem~\ref{thm:t1a}. Dotted lines: the sharp asymptote $B$ of Theorem~\ref{thm:t1b}. Dash-dotted lines: the distributional value $\sigma\sqrt{2\log(2|\calX|)}$ of Theorem~\ref{thm:t1c}. (a) Adversarial regime: the plateau lies exactly on the dotted line and the dashed asymptote is $19$ times higher. (b) Distributional regime: the plateau equals the realized $\norminf{\varepsilon}$, slightly below $B$.}
\label{fig:t1abc}
\end{figure}

\paragraph{Results.} Figure~\ref{fig:t1abc} shows four outcomes.
\begin{enumerate}[leftmargin=1.5em, itemsep=1pt, topsep=2pt]
\item The bound of Theorem~\ref{thm:t1a} holds at every iteration in every cell, with no violation.
\item The shaping-identity assertion passes to $10^{-9}$ for every $B$ and every draw.
\item In the adversarial regime the error converges to exactly $B$, as predicted by Theorem~\ref{thm:t1b}(b), while the asymptote of Theorem~\ref{thm:t1a} lies higher by the predicted factor $(1+\gamma)/(1-\gamma) = 19$.
\item In the distributional regime the plateau equals the realized $\norminf{\varepsilon}$, which is below $B$; for 10 independent uniform draws its expected value is $\tfrac{10}{11}B \approx 0.91B$. The distributional bound with $\sigma = B/\sqrt3$ evaluates to about $1.41B$ at $|\calX| = 10$: it is valid but less informative than $B$, as Proposition~\ref{prop:crossover} predicts for such a small state space.
\end{enumerate}

\subsection{Decision quality}

\begin{figure}[H]
\centering
\includegraphics[width=\textwidth]{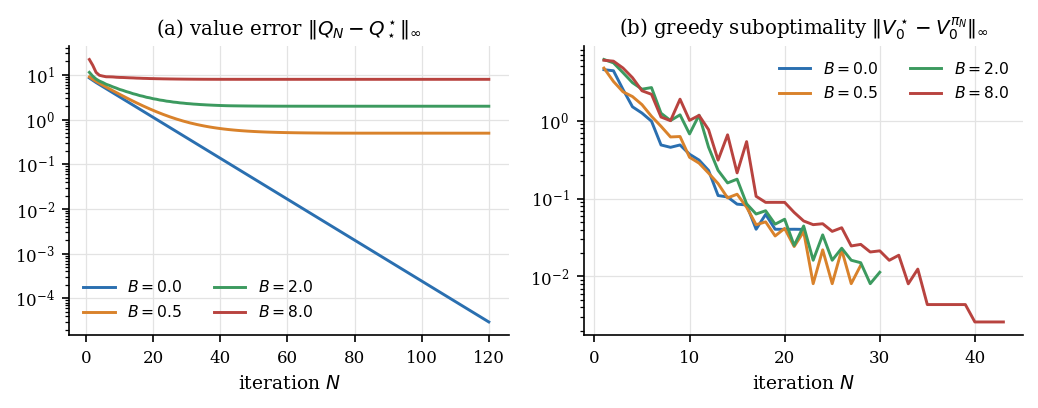}
\caption{Decision quality along shaped value iteration on a random GA-MDP with $|\calX| = 90$ and $\gamma = 0.9$, averaged over five error draws. (a) The value error converges to the realized $\norminf{\varepsilon}$, about $B$. (b) The suboptimality of the greedy policy vanishes for every $B$ (curves stop when it reaches exactly zero).}
\label{fig:decision}
\end{figure}

We test Proposition~\ref{prop:decision} on a random GA-MDP with $|\calX| = 90$ ($|\calS| = 30$, $|\calA| = 4$, $|\calG| = 3$) and $\gamma = 0.9$, for uniform errors of size $B \in \{0, 0.5, 2, 8\}$ (five draws each, 120 iterations from $Q_0 = 0$); the script asserts part (o) to $2\times10^{-14}$ and the loss bound of part (b). Figure~\ref{fig:decision} shows the predicted contrast: the value error plateaus at $\norminf{\varepsilon}$, while the greedy suboptimality vanishes for every $B$. The greedy policy is optimal after 17 to 36 iterations in all runs, against 23 for a perfect scorer, well within the conservative guarantee of part (a) (about 70 iterations, as the action gap is small, $\Delta \approx 0.013$).

\subsection{Policy-gradient quantities}

On a random GA-MDP with $|\calX| = 200$, $|\calA| = 4$ and $\gamma = 0.95$, and a random stochastic policy, we compute exact policy values with and without shaping. For five arbitrary potentials, the advantage functions agree to $3\times10^{-14}$, the objective shift of Corollary~\ref{cor:invariance}(d) holds to $10^{-14}$, and the temporal-difference residuals of Proposition~\ref{prop:gae} agree to $3\times10^{-14}$.

\begin{figure}[H]
\centering
\includegraphics[width=\textwidth]{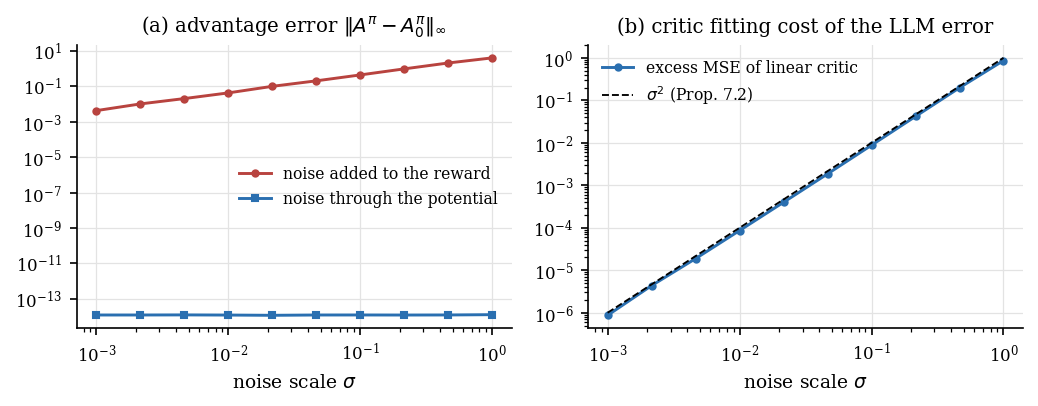}
\caption{Policy-gradient quantities on a random GA-MDP ($|\calX| = 200$, $\gamma = 0.95$), averaged over ten draws per noise level. (a) Advantage error caused by Gaussian noise of scale $\sigma$ entering through the potential (round-off level) or added to the reward (grows with $\sigma$). (b) Excess mean-squared error of a linear critic fitted to the LLM-shaped target, compared with $\sigma^2$.}
\label{fig:pg}
\end{figure}

Figure~\ref{fig:pg} contrasts two ways in which noise of the same scale $\sigma$ can enter. Through the potential, with $\Phi^\star = V^\pi_0$, the advantages are unchanged up to round-off for every $\sigma$. Added directly to the reward, as in the perturbed-reward setting of~\cite{wang2020perturbed}, the same noise changes the advantages by an amount that grows linearly with $\sigma$, about $4\sigma$ here. The second panel fits a linear critic with 20 random features and a bias to the LLM-shaped target, which equals $-\varepsilon$ in this setting, and reports its excess mean-squared error. It follows $\sigma^2(1 - 21/200)$, slightly below the bound $\sigma^2$ of Proposition~\ref{prop:critic}, because the features absorb a fraction of the noise.

% =====================================================================
\section{Illustrative structural DoorKey-6x6 run}
\label{sec:illustrative}

The toy GA-MDP is generic. We now repeat the check on an MDP whose structure matches MiniGrid DoorKey-6x6~\cite{chevalier2023minigrid}, the environment of the companion paper's pilot, with a mock LLM potential. The state space is large enough for the $\log|\calX|$ factor of Theorem~\ref{thm:t1c} to matter, which lets us observe the crossover of Proposition~\ref{prop:crossover}. The run takes about five seconds on a laptop CPU. The same experiment with the real environment and Qwen-2.5:14b~\cite{qwen2024qwen25} is left to the empirical sequel.

\paragraph{Setup.} The model is a $6\times6$ grid with 576 augmented states (position, key held, door open, orientation), 5 actions (turn left, turn right, move forward, pick up, toggle), deterministic transitions and reward $+1$ at the goal cell once the door is open; $\gamma = 0.95$. The reference potential is $\Phi^\star = \Vs_0$, computed by exact value iteration. The mock LLM potential is $\Phi_{\LLM} = \Phi^\star + \varepsilon$ with $\varepsilon(x)$ drawn i.i.d.\ from $\calN(0,\sigma^2)$ and clipped to $[-B,B]$, $B = 0.5$. The clipping models a scorer that is accurate on most states, with outliers capped at $B$; clipped Gaussian errors remain $\sigma^2$-sub-Gaussian (Lemma~\ref{lem:clip} in Appendix~\ref{app:maximal}).

\paragraph{Measurement.} For $\sigma \in \{0.01, 0.03, 0.05, 0.10, 0.15, 0.20, 0.30\}$ we run shaped value iteration from $Q_0 = 0$ for 100 iterations with 5 independent draws of $\varepsilon$, and compare the final error $\norminf{Q_{100} - \Qs_\star}$ with the realized sup norm $\hat B = \E\norminf{\varepsilon}$ (the exact value predicted by Theorem~\ref{thm:t1b}), with the distributional bound $\hat\sigma\sqrt{2\log(2|\calX|)}$ of Theorem~\ref{thm:t1c}, and with the a priori worst case $B = 0.5$. Here $\hat\sigma$ is the empirical standard deviation of the clipped errors.

\begin{table}[h]
\centering
\small
\begin{tabular}{@{}ccccccl@{}}
\toprule
$\sigma$ & $\hat\sigma$ & $\hat B$ (realized) & Final error & Thm.~\ref{thm:t1c} bound & A priori $B$ & Tighter a priori bound \\
\midrule
$0.01$ & $0.010$ & $0.033$ & $0.033$ & $0.038$ & $0.5$ & Theorem~\ref{thm:t1c} \\
$0.03$ & $0.030$ & $0.098$ & $0.099$ & $0.112$ & $0.5$ & Theorem~\ref{thm:t1c} \\
$0.05$ & $0.050$ & $0.164$ & $0.164$ & $0.187$ & $0.5$ & Theorem~\ref{thm:t1c} \\
$0.10$ & $0.100$ & $0.328$ & $0.329$ & $0.375$ & $0.5$ & Theorem~\ref{thm:t1c} \\
$0.15$ & $0.150$ & $0.487$ & $0.488$ & $0.562$ & $0.5$ & $B$ \\
$0.20$ & $0.197$ & $0.500$ & $0.502$ & $0.741$ & $0.5$ & $B$ (clip saturated) \\
$0.30$ & $0.274$ & $0.500$ & $0.503$ & $1.030$ & $0.5$ & $B$ (clip saturated) \\
\bottomrule
\end{tabular}
\caption{Structural DoorKey-6x6 model, $|\calX| = 576$, $\gamma = 0.95$, $B = 0.5$, averages over 5 draws. The crossover threshold is $\sigma^\dagger = 0.5/\sqrt{2\log 1152} \approx 0.133$.}
\label{tab:doorkey}
\end{table}

\paragraph{Observations.} First, the final error matches the realized $\hat B$ to within 1\% for every $\sigma$, which confirms Theorem~\ref{thm:t1b}(b) on a structured MDP; the residual difference is the transient term $\gamma^{100}D_0$. Second, the distributional bound lies above the realized error in every row, as expected, and is within about 15\% of it while the clip is inactive. Third, the a priori comparison follows Proposition~\ref{prop:crossover} exactly: for $\sigma \le 0.10 < \sigma^\dagger$ the distributional bound is below $B$, and for $\sigma \ge 0.15 > \sigma^\dagger$ the worst-case bound is tighter; from $\sigma = 0.20$ the clip saturates and the realized error equals $B$.

\begin{figure}[H]
\centering
\figorbox{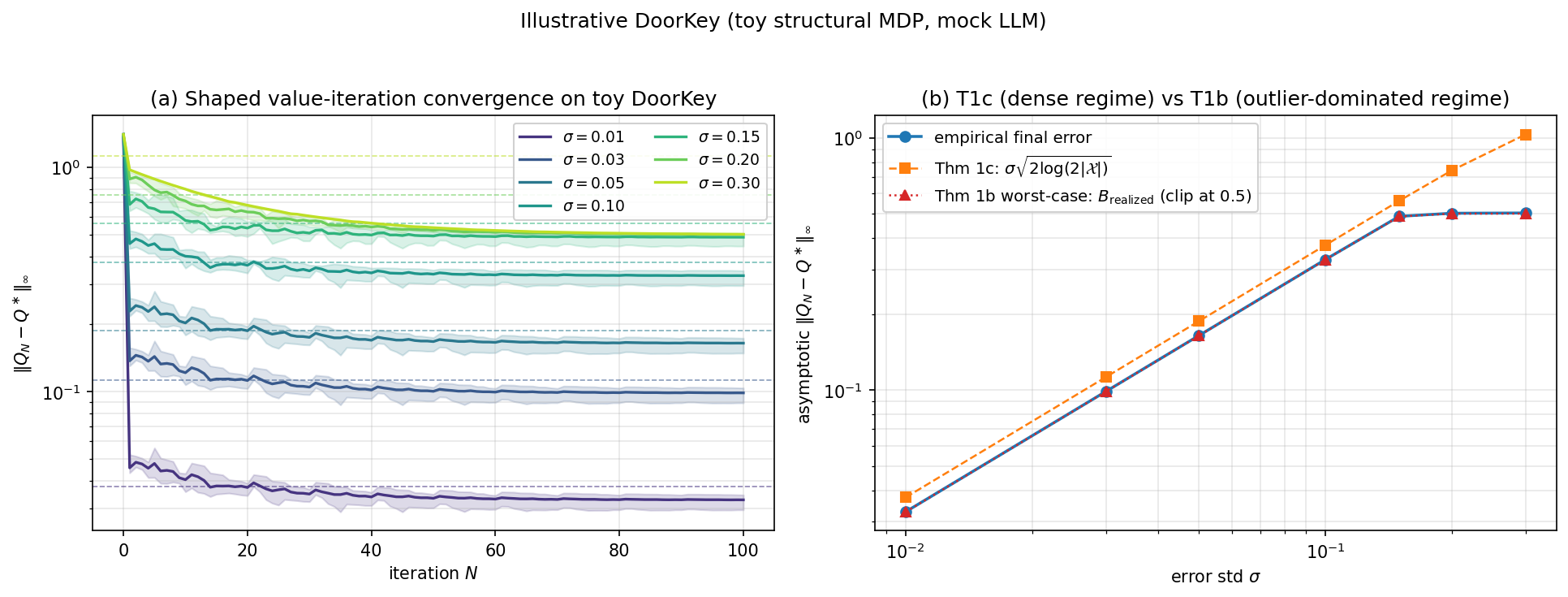}
\caption{Structural DoorKey-6x6 model ($|\calX|=576$) with a mock Gaussian LLM potential clipped at $B=0.5$. (a) Per-iteration error $\norminf{Q_N - \Qs_\star}$ for seven values of $\sigma$: geometric decay for about 30 iterations, then a plateau at the realized $\norminf{\varepsilon}$. (b) Asymptotic error (blue), distributional bound (orange) and realized sup norm (red), on log-log axes. The distributional bound beats the a priori value $B$ below $\sigma^\dagger \approx 0.133$ and loses above it.}
\label{fig:illustrative-doorkey}
\end{figure}

% =====================================================================
\section{Discussion}
\label{sec:discussion}

\paragraph{Layers of protection against LLM scoring error.} Combined with the companion paper, our results give four guarantees for potential-based LLM shaping, each holding for arbitrary scoring error:
\begin{enumerate}[leftmargin=1.5em, itemsep=1pt, topsep=2pt, label=(\arabic*)]
\item \emph{Optimal policies} are unchanged (Corollary~\ref{cor:invariance}(a) and~\cite{hounwanou2026policyinvariance}).
\item \emph{Decisions along training} are unaffected: greedy policies become optimal at the same iteration and lose the same value as with a perfect scorer (Proposition~\ref{prop:decision}).
\item \emph{Policy-gradient directions} are unchanged when advantages are exact, and GAE estimates are unchanged when the critic is exact (Corollary~\ref{cor:invariance}(c), Proposition~\ref{prop:gae}).
\item \emph{Values} are shifted by exactly $-\varepsilon$, of size $\norminf{\varepsilon}$ in the worst case and about $\sigma\sqrt{2\log(2|\calX|)}$ under sub-Gaussian errors (Theorems~\ref{thm:t1b} and~\ref{thm:t1c}); with an approximate critic, this shift is the only channel through which the LLM error affects training (Proposition~\ref{prop:critic}).
\end{enumerate}
Text2Reward~\cite{xie2024text2reward}, Eureka~\cite{ma2024eureka} and other approaches that emit dense, non-potential rewards~\cite{kwon2023reward,klissarov2024motif} do not come with these guarantees in general, because an error in a non-potential reward does not telescope. Restricting the LLM to the role of a potential is the design choice that makes all four hold.

\paragraph{What shaping can and cannot buy.} The identities of Section~\ref{sec:identity} also clarify the limits of potential-based shaping. Exact value iteration and exact policy gradients behave the same with any potential, so in the exact setting shaping cannot speed up learning either. Its benefits arise only with sampling and function approximation, through the critic offset of Proposition~\ref{prop:gae} or the initialization offset of~\cite{wiewiora2003}: a potential close to $\Vs_0$ gives a critic target $V^\pi_0 - \Phi$ that is nearly constant and therefore easy to fit, and gives informative temporal-difference residuals early in training. The scoring error degrades exactly this benefit, by adding the unstructured component $-\varepsilon$ to the target. Our bounds thus measure the price of an imperfect scorer in the only place where the scorer could help.

\paragraph{Design implications.} Three practical consequences follow. First, calibration pays: reducing $\sigma$, for example through in-context examples, chain-of-thought scoring or averaging several samples, reduces the bias through Theorem~\ref{thm:t1c} and the critic noise through Proposition~\ref{prop:critic}, while rare large errors cost only through $B$. Second, the scale $c$ multiplies both the useful signal and the error, so it should be chosen together with the critic's capacity rather than as large as possible. Third, the potential must be evaluated at the next augmented state, including at subgoal switches (Remark~\ref{rem:form}); implementations that keep the old subgoal in $\gamma\Phi(s',g)$ lose the exact identities.

\paragraph{What this paper does not address.} Two questions are left to later work. The first is sample complexity: how many interactions does the hybrid architecture need to reach near-optimality, and when does the LLM's subgoal structure yield a provable advantage over flat RL? Answering it requires PAC lower and upper bounds and assumptions on the factorization of the state space, which would widen the scope and audience of this paper considerably. The second is validation in real environments with a real LLM, described in Section~\ref{sec:estimation}.

% =====================================================================
\section{Limitations}
\label{sec:limitations}

\begin{enumerate}[leftmargin=1.5em, itemsep=2pt, topsep=2pt, label=(\arabic*)]
\item \textbf{Fixed potential.} We assume the LLM scores are cached, so $\Phi_{\LLM}$ does not change during training. If scores are re-sampled or the LLM is updated, the potential becomes time-dependent; dynamic potential-based shaping~\cite{devlin2012dynamic,harutyunyan2015expressing} preserves invariance when the shaping term uses the potentials at the correct time steps, but our convergence rates would need an extra drift term.
\item \textbf{Exact operators.} Sections~\ref{sec:bounded} and~\ref{sec:distributional} analyse exact value iteration on a finite augmented space. Sampled and approximate updates are covered only through the target perturbation of Proposition~\ref{prop:td} and the critic analysis of Section~\ref{sec:pg}; finite-sample rates in the style of~\cite{munos2008finite} remain to be derived.
\item \textbf{Episodic tasks.} In episodic tasks the identities require the potential to vanish at terminal states~\cite{grzes2017episodic}; otherwise an extra terminal term appears (Appendix~\ref{app:trajectory}). Our discounted analysis applies directly to the continuing formulation, and to episodic tasks once the terminal potential is set to zero.
\item \textbf{Sub-Gaussian model.} Theorem~\ref{thm:t1c} assumes sub-Gaussian errors. LLM scores may have heavier tails or be correlated across similar states; correlation does not affect Theorem~\ref{thm:t1c} but does affect Proposition~\ref{prop:td}, and heavier tails worsen the logarithmic factor. Whether the model holds for real scorers is an empirical question.
\item \textbf{Mock LLM in the illustrative run.} Section~\ref{sec:illustrative} uses a structural model of DoorKey-6x6 and a synthetic Gaussian potential. It validates the methodology and the identities, not the behaviour of a real LLM in the real environment.
\item \textbf{Subgoal form.} We use the augmented-state shaping term $\gamma\Phi(x') - \Phi(x)$. Systems that keep the old subgoal in the next potential, or that use state-action potentials~\cite{wiewiora2003principled}, require the corresponding variant of Lemma~\ref{lem:shaping-identity}.
\end{enumerate}

% =====================================================================
\section{Conclusion}
\label{sec:conclusion}

Potential-based LLM shaping on a Goal-Augmented MDP preserves the optimal policies regardless of the LLM's scoring error. We have shown what that error does affect during training, and by how much. A generic perturbation argument bounds the value bias by $(1+\gamma)B/(1-\gamma)$; the shaping identity on the augmented state space shows that the true bias is exactly $\norminf{\varepsilon}$, that the generic bound is pessimistic by $(1+\gamma)/(1-\gamma)$, and that greedy decisions are not affected at any iteration. Under sub-Gaussian errors the bias is at most $\sigma\sqrt{2\log(2|\calX|)}$, which improves on the worst case below an explicit noise threshold. For policy-gradient methods, shaping shifts the objective by a constant and leaves advantages and temporal-difference residuals unchanged, so the LLM error acts only through the critic, with mean-square effect at most $\sigma^2$. Exact computations on a toy GA-MDP and a structural DoorKey-6x6 model confirm each statement.

\paragraph{Companion and follow-up work.} The fixed-point guarantee is established in the companion paper~\cite{hounwanou2026policyinvariance}. A planned empirical paper will measure $(\sigma, B)$ for Qwen-2.5:14b on the MiniGrid family with the procedure of Section~\ref{sec:estimation}, test Theorem~\ref{thm:t1c} on real learning curves, and compare against flat PPO. A separate technical report will address sample complexity and the conditions under which LLM-augmented RL provably outperforms flat RL.

% =====================================================================
\section*{Reproducibility statement}

All numerical values and figures are produced by scripts in the accompanying repository, \url{https://github.com/chrishounwanou/convergence-dynamics-llm-rl},
with fixed seeds, no external compute and no LLM API calls. The \texttt{README} maps each figure and table to its script. Dependencies are Python 3.11 or later, NumPy and Matplotlib; both scripts finish in under ten seconds on a laptop CPU. The shaping identity of Lemma~\ref{lem:shaping-identity} is checked by an assertion to a tolerance of $10^{-9}$.

% =====================================================================
\bibliographystyle{plain}
\bibliography{references}

@article{hounwanou2026policyinvariance,
  author  = {Christophe D. Hounwanou and John Emeka Eze and Ya\'e U. Gaba},
  title   = {Policy-Invariant Reward Shaping from {LLM} Feedback: A Framework for Hybrid {RL} Agents},
  journal = {arXiv preprint arXiv:2608.18008},
  year    = {2026},
  url     = {https://arxiv.org/abs/2608.18008}
}

@inproceedings{ng1999shaping,
  author    = {Andrew Y. Ng and Daishi Harada and Stuart Russell},
  title     = {Policy Invariance Under Reward Transformations: Theory and Application to Reward Shaping},
  booktitle = {International Conference on Machine Learning (ICML)},
  year      = {1999},
  pages     = {278--287}
}

@article{wiewiora2003,
  author  = {Eric Wiewiora},
  title   = {Potential-Based Shaping and {Q}-Value Initialization are Equivalent},
  journal = {Journal of Artificial Intelligence Research},
  volume  = {19},
  year    = {2003},
  pages   = {205--208},
  doi     = {10.1613/jair.1190}
}

@inproceedings{devlin2012dynamic,
  author    = {Sam Devlin and Daniel Kudenko},
  title     = {Dynamic Potential-Based Reward Shaping},
  booktitle = {International Conference on Autonomous Agents and Multiagent Systems (AAMAS)},
  year      = {2012},
  pages     = {433--440}
}

@book{boucheron2013concentration,
  author    = {St\'ephane Boucheron and G\'abor Lugosi and Pascal Massart},
  title     = {Concentration Inequalities: A Nonasymptotic Theory of Independence},
  publisher = {Oxford University Press},
  year      = {2013},
  doi       = {10.1093/acprof:oso/9780199535255.001.0001}
}

@inproceedings{xie2024text2reward,
  author    = {Tianbao Xie and Siheng Zhao and Chen Henry Wu and Yitao Liu and Qian Luo and Victor Zhong and Yanchao Yang and Tao Yu},
  title     = {{Text2Reward}: Reward Shaping with Language Models for Reinforcement Learning},
  booktitle = {International Conference on Learning Representations (ICLR)},
  year      = {2024},
  url       = {https://arxiv.org/abs/2309.11489}
}

@inproceedings{ma2024eureka,
  author    = {Yecheng Jason Ma and William Liang and Guanzhi Wang and De-An Huang and Osbert Bastani and Dinesh Jayaraman and Yuke Zhu and Linxi Fan and Anima Anandkumar},
  title     = {{Eureka}: Human-Level Reward Design via Coding Large Language Models},
  booktitle = {International Conference on Learning Representations (ICLR)},
  year      = {2024},
  url       = {https://arxiv.org/abs/2310.12931}
}

@inproceedings{wiewiora2003principled,
  author    = {Eric Wiewiora and Garrison W. Cottrell and Charles Elkan},
  title     = {Principled Methods for Advising Reinforcement Learning Agents},
  booktitle = {International Conference on Machine Learning (ICML)},
  year      = {2003},
  pages     = {792--799}
}

@inproceedings{harutyunyan2015expressing,
  author    = {Anna Harutyunyan and Sam Devlin and Peter Vrancx and Ann Now\'e},
  title     = {Expressing Arbitrary Reward Functions as Potential-Based Advice},
  booktitle = {AAAI Conference on Artificial Intelligence},
  year      = {2015},
  pages     = {2652--2658}
}

@inproceedings{grzes2017episodic,
  author    = {Marek Grze\'s},
  title     = {Reward Shaping in Episodic Reinforcement Learning},
  booktitle = {International Conference on Autonomous Agents and Multiagent Systems (AAMAS)},
  year      = {2017},
  pages     = {565--573}
}

@inproceedings{gao2015hierarchical,
  author    = {Yang Gao and Francesca Toni},
  title     = {Potential Based Reward Shaping for Hierarchical Reinforcement Learning},
  booktitle = {International Joint Conference on Artificial Intelligence (IJCAI)},
  year      = {2015},
  pages     = {3504--3510}
}

@book{puterman1994mdp,
  author    = {Martin L. Puterman},
  title     = {Markov Decision Processes: Discrete Stochastic Dynamic Programming},
  publisher = {John Wiley \& Sons},
  year      = {1994}
}

@book{bertsekas1996ndp,
  author    = {Dimitri P. Bertsekas and John N. Tsitsiklis},
  title     = {Neuro-Dynamic Programming},
  publisher = {Athena Scientific},
  year      = {1996}
}

@article{singh1994upper,
  author  = {Satinder P. Singh and Richard C. Yee},
  title   = {An Upper Bound on the Loss from Approximate Optimal-Value Functions},
  journal = {Machine Learning},
  volume  = {16},
  number  = {3},
  pages   = {227--233},
  year    = {1994}
}

@inproceedings{munos2005error,
  author    = {R\'emi Munos},
  title     = {Error Bounds for Approximate Value Iteration},
  booktitle = {AAAI Conference on Artificial Intelligence},
  year      = {2005},
  pages     = {1006--1011}
}

@article{munos2008finite,
  author  = {R\'emi Munos and Csaba Szepesv\'ari},
  title   = {Finite-Time Bounds for Fitted Value Iteration},
  journal = {Journal of Machine Learning Research},
  volume  = {9},
  pages   = {815--857},
  year    = {2008}
}

@inproceedings{wang2020perturbed,
  author    = {Jingkang Wang and Yang Liu and Bo Li},
  title     = {Reinforcement Learning with Perturbed Rewards},
  booktitle = {AAAI Conference on Artificial Intelligence},
  volume    = {34},
  pages     = {6202--6209},
  year      = {2020}
}

@inproceedings{sutton2000policy,
  author    = {Richard S. Sutton and David McAllester and Satinder Singh and Yishay Mansour},
  title     = {Policy Gradient Methods for Reinforcement Learning with Function Approximation},
  booktitle = {Advances in Neural Information Processing Systems (NeurIPS)},
  volume    = {12},
  pages     = {1057--1063},
  year      = {2000}
}

@inproceedings{schulman2016gae,
  author    = {John Schulman and Philipp Moritz and Sergey Levine and Michael I. Jordan and Pieter Abbeel},
  title     = {High-Dimensional Continuous Control Using Generalized Advantage Estimation},
  booktitle = {International Conference on Learning Representations (ICLR)},
  year      = {2016}
}

@article{schulman2017ppo,
  author  = {John Schulman and Filip Wolski and Prafulla Dhariwal and Alec Radford and Oleg Klimov},
  title   = {Proximal Policy Optimization Algorithms},
  journal = {arXiv preprint arXiv:1707.06347},
  year    = {2017}
}

@article{agarwal2021theory,
  author  = {Alekh Agarwal and Sham M. Kakade and Jason D. Lee and Gaurav Mahajan},
  title   = {On the Theory of Policy Gradient Methods: Optimality, Approximation, and Distribution Shift},
  journal = {Journal of Machine Learning Research},
  volume  = {22},
  number  = {98},
  pages   = {1--76},
  year    = {2021}
}

@book{vershynin2018hdp,
  author    = {Roman Vershynin},
  title     = {High-Dimensional Probability: An Introduction with Applications in Data Science},
  publisher = {Cambridge University Press},
  year      = {2018}
}

@article{sutton1999options,
  author  = {Richard S. Sutton and Doina Precup and Satinder Singh},
  title   = {Between {MDPs} and Semi-{MDPs}: A Framework for Temporal Abstraction in Reinforcement Learning},
  journal = {Artificial Intelligence},
  volume  = {112},
  number  = {1--2},
  pages   = {181--211},
  year    = {1999}
}

@inproceedings{kaelbling1993goals,
  author    = {Leslie Pack Kaelbling},
  title     = {Learning to Achieve Goals},
  booktitle = {International Joint Conference on Artificial Intelligence (IJCAI)},
  year      = {1993},
  pages     = {1094--1098}
}

@inproceedings{schaul2015uvfa,
  author    = {Tom Schaul and Daniel Horgan and Karol Gregor and David Silver},
  title     = {Universal Value Function Approximators},
  booktitle = {International Conference on Machine Learning (ICML)},
  series    = {PMLR},
  volume    = {37},
  pages     = {1312--1320},
  year      = {2015}
}

@inproceedings{kwon2023reward,
  author    = {Minae Kwon and Sang Michael Xie and Kalesha Bullard and Dorsa Sadigh},
  title     = {Reward Design with Language Models},
  booktitle = {International Conference on Learning Representations (ICLR)},
  year      = {2023}
}

@inproceedings{du2023ellm,
  author    = {Yuqing Du and Olivia Watkins and Zihan Wang and C\'edric Colas and Trevor Darrell and Pieter Abbeel and Abhishek Gupta and Jacob Andreas},
  title     = {Guiding Pretraining in Reinforcement Learning with Large Language Models},
  booktitle = {International Conference on Machine Learning (ICML)},
  series    = {PMLR},
  volume    = {202},
  pages     = {8657--8677},
  year      = {2023}
}

@inproceedings{klissarov2024motif,
  author    = {Martin Klissarov and Pierluca D'Oro and Shagun Sodhani and Roberta Raileanu and Pierre-Luc Bacon and Pascal Vincent and Amy Zhang and Mikael Henaff},
  title     = {Motif: Intrinsic Motivation from Artificial Intelligence Feedback},
  booktitle = {International Conference on Learning Representations (ICLR)},
  year      = {2024}
}

@inproceedings{carta2023glam,
  author    = {Thomas Carta and Cl\'ement Romac and Thomas Wolf and Sylvain Lamprier and Olivier Sigaud and Pierre-Yves Oudeyer},
  title     = {Grounding Large Language Models in Interactive Environments with Online Reinforcement Learning},
  booktitle = {International Conference on Machine Learning (ICML)},
  series    = {PMLR},
  volume    = {202},
  pages     = {3676--3713},
  year      = {2023}
}

@inproceedings{ahn2022saycan,
  author    = {Michael Ahn and others},
  title     = {Do As {I} Can, Not As {I} Say: Grounding Language in Robotic Affordances},
  booktitle = {Conference on Robot Learning (CoRL)},
  series    = {PMLR},
  volume    = {205},
  pages     = {287--318},
  year      = {2022}
}

@inproceedings{chevalier2023minigrid,
  author    = {Maxime Chevalier-Boisvert and Bolun Dai and Mark Towers and Rodrigo de Lazcano and Lucas Willems and Salem Lahlou and Suman Pal and Pablo Samuel Castro and Jordan Terry},
  title     = {Minigrid \& Miniworld: Modular \& Customizable Reinforcement Learning Environments for Goal-Oriented Tasks},
  booktitle = {Advances in Neural Information Processing Systems (NeurIPS), Datasets and Benchmarks Track},
  year      = {2023}
}

@article{qwen2024qwen25,
  author  = {{Qwen Team}},
  title   = {Qwen2.5 Technical Report},
  journal = {arXiv preprint arXiv:2412.15115},
  year    = {2024}
}

% =====================================================================

\newpage
\appendix

\section{Maximal inequality for sub-Gaussian variables}
\label{app:maximal}

For completeness we prove the bound used in Theorem~\ref{thm:t1c}(a) and Proposition~\ref{prop:critic}; see~\cite{boucheron2013concentration,vershynin2018hdp} for this and sharper versions.

\begin{lemma}\label{lem:maximal}
Let $X_1, \dots, X_n$ be zero-mean $\sigma^2$-sub-Gaussian random variables, not necessarily independent. Then
\[
\E\Bigl[\max_{1\le i\le n}|X_i|\Bigr] \le \sigma\sqrt{2\log(2n)}.
\]
\end{lemma}

\begin{proof}
Write $\max_i|X_i| = \max_{j \le 2n} Y_j$ with $Y_{2i-1} = X_i$ and $Y_{2i} = -X_i$; each $Y_j$ is $\sigma^2$-sub-Gaussian. For $\lambda > 0$, Jensen's inequality and the bound of a maximum of non-negative terms by their sum give
\[
e^{\lambda\E[\max_j Y_j]} \le \E\bigl[e^{\lambda\max_j Y_j}\bigr] \le \sum_{j=1}^{2n}\E\bigl[e^{\lambda Y_j}\bigr] \le 2n\,e^{\lambda^2\sigma^2/2}.
\]
Taking logarithms, $\E[\max_j Y_j] \le \log(2n)/\lambda + \lambda\sigma^2/2$. The choice $\lambda = \sqrt{2\log(2n)}/\sigma$ gives the result.
\end{proof}

The illustrative run of Section~\ref{sec:illustrative} uses clipped Gaussian errors. The next lemma shows that clipping preserves the sub-Gaussian parameter, so Theorem~\ref{thm:t1c} applies with the original $\sigma$.

\begin{lemma}\label{lem:clip}
Let $X \sim \calN(0,\sigma^2)$ and $Y = \max\{-B, \min\{B, X\}\}$ for some $B > 0$. Then $\E[Y] = 0$ and $Y$ is $\sigma^2$-sub-Gaussian.
\end{lemma}

\begin{proof}
$Y$ is symmetric because $X$ is and clipping is an odd function, so $\E[Y] = 0$ and $\E[e^{\lambda Y}] = \E[\cosh(\lambda Y)]$. Since $|Y| \le |X|$ and $\cosh$ is increasing in the absolute value of its argument, $\E[\cosh(\lambda Y)] \le \E[\cosh(\lambda X)] = e^{\lambda^2\sigma^2/2}$.
\end{proof}

In particular, the realized standard deviation $\hat\sigma$ of the clipped errors is at most $\sigma$, as seen in Table~\ref{tab:doorkey}; using $\hat\sigma$ in place of $\sigma$ in the table is a heuristic, while $\sigma$ itself gives a guaranteed bound.

\section{Greedy policies of approximate Q-functions}
\label{app:greedy}

The following bound is classical~\cite{singh1994upper,bertsekas1996ndp}; we include a proof because Proposition~\ref{prop:decision} applies it in the augmented space.

\begin{lemma}\label{lem:greedy-loss}
Let $Q$ satisfy $\norminf{Q - \Qs_0} \le \eta$ and let $\pi$ be greedy with respect to $Q$. Then $\norminf{\Vs_0 - V^\pi_0} \le 2\eta/(1-\gamma)$.
\end{lemma}

\begin{proof}
Fix $x$, let $a = \pi(x)$ and let $a^\star \in \calA^\star(x)$. Since $Q(x,a) \ge Q(x,a^\star)$,
\[
\Qs_0(x,a^\star) - \Qs_0(x,a) \le \bigl(\Qs_0(x,a^\star) - Q(x,a^\star)\bigr) + \bigl(Q(x,a) - \Qs_0(x,a)\bigr) \le 2\eta.
\]
Moreover $\Vs_0(x) - V^\pi_0(x) = \Qs_0(x,a^\star) - \Qs_0(x,a) + \gamma\,\E_{x' \sim \tilde P(\cdot\mid x,a)}[\Vs_0(x') - V^\pi_0(x')]$, so $\norminf{\Vs_0 - V^\pi_0} \le 2\eta + \gamma\norminf{\Vs_0 - V^\pi_0}$, which rearranges to the claim.
\end{proof}

\section{Trajectory form of the shaping identity}
\label{app:trajectory}

The identities of Section~\ref{sec:identity} have a pathwise counterpart, which explains the telescoping argument of Section~\ref{sec:bounded} and the role of terminal states.

\begin{lemma}\label{lem:trajectory}
For any trajectory $x_0, a_0, x_1, \dots, x_T$ of the GA-MDP and any bounded $\Phi$,
\[
\sum_{t=0}^{T-1}\gamma^t\bigl(\gamma\Phi(x_{t+1}) - \Phi(x_t)\bigr) = \gamma^T\Phi(x_T) - \Phi(x_0).
\]
Consequently the shaped discounted return equals the unshaped return minus $\Phi(x_0)$ plus $\gamma^T\Phi(x_T)$.
\end{lemma}

\begin{proof}
The sum telescopes: the term $\gamma^{t+1}\Phi(x_{t+1})$ produced at step $t$ cancels the term $-\gamma^{t+1}\Phi(x_{t+1})$ produced at step $t+1$.
\end{proof}

In the continuing discounted setting, $\gamma^T\Phi(x_T) \to 0$ as $T \to \infty$ because $\Phi$ is bounded, so every return is shifted by $-\Phi(x_0)$ and taking expectations recovers Lemma~\ref{lem:shaping-identity-policy}. In an episodic task that stops at a random time $T$, the extra term $\gamma^T\Phi(x_T)$ depends on when and where the episode ends and hence on the policy, unless $\Phi$ vanishes at terminal states. This is the condition identified by Grze\'s~\cite{grzes2017episodic}, and it is the condition under which our results extend to episodic tasks.

Applied to the scoring error, Lemma~\ref{lem:trajectory} gives $\sum_t\gamma^t(\gamma\varepsilon(x_{t+1}) - \varepsilon(x_t)) \to -\varepsilon(x_0)$: along every trajectory the accumulated effect of the one-step perturbations of Proposition~\ref{prop:td} is the single term $-\varepsilon(x_0)$, which is why the bias in Theorem~\ref{thm:t1b} does not grow with the horizon.

\section{Shaping with the previous subgoal}
\label{app:oldform}

Some implementations compute the shaping term as $F_{\mathrm{old}}(x,x') = \gamma\Phi(s', g) - \Phi(s,g)$, keeping the subgoal that was active before the transition. Writing $x' = (s', g')$,
\[
F_{\mathrm{old}}(x,x') = F_\Phi(x,x') + \rho(x,x'), \qquad \rho(x,x') := \gamma\bigl(\Phi(s',g) - \Phi(s',g')\bigr),
\]
and $\rho = 0$ on every transition where the subgoal does not change.

\begin{proposition}\label{prop:oldform}
Shaping with $F_{\mathrm{old}}$ is equivalent to shaping with $F_\Phi$ on the GA-MDP whose task reward is $R + \rho$. Its optimal policies are those of the unshaped GA-MDP with reward $R + \rho$, which may differ from those with reward $R$. If $\Phi$ takes values in $[0,c]$, then $|\rho| \le \gamma c$ and the optimal Q-functions of the two unshaped problems differ by at most $\gamma c/(1-\gamma)$ in sup norm.
\end{proposition}

\begin{proof}
The equivalence is the decomposition above, and the statement about optimal policies follows from Corollary~\ref{cor:invariance}(a) applied to the reward $R + \rho$. The bound on $\rho$ holds because both potentials lie in $[0,c]$. Finally, the optimality operators for rewards $R$ and $R + \rho$ differ by at most $\norminf{\rho}$, so their fixed points differ by at most $\norminf{\rho}/(1-\gamma)$ by the same recursion as in the proof of Theorem~\ref{thm:t1a}.
\end{proof}

When the planner switches subgoal right after the old one is completed, $\Phi(s',g)$ is typically close to $c$ and $\Phi(s',g')$ close to $0$, so $\rho \approx \gamma c$ acts as a bonus for completing subgoals. Such a bonus may be desirable, but it is a non-potential reward: it is no longer covered by the invariance guarantees, and an inaccurate planner or completion oracle can then bias the learned policy.

\section{Verification procedure}
\label{app:algo}

Algorithm~\ref{alg:verify} summarizes the computation behind Figure~\ref{fig:t1abc}; the DoorKey run of Section~\ref{sec:illustrative} follows the same steps with clipped Gaussian errors.

\begin{algorithm}[h]
\caption{Exact verification of Theorems~\ref{thm:t1a} to~\ref{thm:t1c}}
\label{alg:verify}
\begin{algorithmic}[1]
\Require GA-MDP $(\calX, \calA, \tilde P, R, \gamma)$, reference potential $\Phi^\star$, bound $B$, regime, iterations $N_{\max}$, draws $K$
\State Compute $\Qs_0$ by unshaped value iteration to tolerance $10^{-12}$
\State $\Qs_\star \gets \Qs_0 - \Phi^\star$ \Comment{Lemma~\ref{lem:shaping-identity}}
\For{$k = 1, \dots, K$}
  \State Draw $\varepsilon$ according to the regime (adversarial: pin two coordinates to $\pm B$; distributional: i.i.d.)
  \State $\Phi_{\LLM} \gets \Phi^\star + \varepsilon$; \ $Q \gets 0$
  \For{$N = 1, \dots, N_{\max}$}
    \State $Q \gets \calT_{\LLM} Q$ \Comment{Equation~\eqref{eq:bellman}}
    \State Record $e_N = \norminf{Q - \Qs_\star}$ and check $e_N \le \gamma^N\norminf{\Qs_\star} + (1+\gamma)B/(1-\gamma)$
  \EndFor
  \State Assert $\norminf{Q_{\mathrm{fix}} - (\Qs_0 - \Phi_{\LLM})} < 10^{-9}$, where $Q_{\mathrm{fix}}$ is the fixed point of $\calT_{\LLM}$
  \State Record the plateau $e_{N_{\max}}$ and the realized $\norminf{\varepsilon}$
\EndFor
\State Compare plateaus with $\norminf{\varepsilon}$, $B$ and $\sigma\sqrt{2\log(2|\calX|)}$
\end{algorithmic}
\end{algorithm}

\section{Notation}
\label{app:notation}

\begin{center}
\small
\begin{tabular}{@{}ll@{}}
\toprule
Symbol & Meaning \\
\midrule
$\calM = (\calS, \calA, P, R, \gamma, \rho_0)$ & base MDP \\
$\calG$, $g$ & set of LLM subgoals, a subgoal \\
$\calX = \calS \times \calG$, $x = (s,g)$ & augmented state space, augmented state \\
$\calM^\calG$ & Goal-Augmented MDP (Definition~\ref{def:gamdp}) \\
$s_{\LLM}(s,g) \in [0,1]$, $c$ & LLM progress score, potential scale \\
$\Phi_{\LLM} = c\,s_{\LLM}$, $\Phi^\star$ & LLM potential, reference potential \\
$F_\Phi(x,x') = \gamma\Phi(x') - \Phi(x)$ & shaping term \\
$\calT_\Phi$, $\calT^\pi_\Phi$ & shaped optimality and evaluation operators \\
$\Qs_\Phi$, $\Vs_\Phi$, $Q^\pi_\Phi$, $V^\pi_\Phi$, $A^\pi_\Phi$ & shaped value functions (index $0$: unshaped) \\
$\Qs_{\LLM}$, $\Qs_\star$ & fixed points with $\Phi_{\LLM}$ and with $\Phi^\star$ \\
$\varepsilon = \Phi_{\LLM} - \Phi^\star$, $B$ & scoring error, bound on $\norminf{\varepsilon}$ \\
$\sigma$, $\sigma^\dagger$ & sub-Gaussian parameter, crossover threshold \\
$D_0 = \norminf{Q_0 - \Qs_{\LLM}}$ & initial distance to the shaped fixed point \\
$\Delta$ & action gap of $\Qs_0$ \\
$\xi(x,x')$ & perturbation of a one-step target \\
\bottomrule
\end{tabular}
\end{center}

\end{document}